\RequirePackage{iftex}
\ifptex
  \PassOptionsToPackage{dvipdfmx}{graphicx}
  \PassOptionsToPackage{dvipdfmx}{hyperref}
\fi
\documentclass[a4paper,11pt]{article}

\usepackage[margin=25mm]{geometry}
\usepackage{microtype}
\usepackage{amsmath,amssymb,amsthm,mathtools}
\usepackage{bm,booktabs,graphicx}
\usepackage[round]{natbib}
\usepackage[hidelinks,unicode]{hyperref}
\newtheorem{theorem}{Theorem}
\newtheorem{proposition}{Proposition}
\newcommand{\M}{\mathcal M}
\newcommand{\R}{\mathbb R}
\newcommand{\E}{E}
\newcommand{\grad}{\operatorname{grad}}
\newcommand{\diver}{\operatorname{div}}
\newcommand{\Exp}{\operatorname{Exp}}
\newcommand{\Dom}{\operatorname{Dom}}
\newcommand{\Id}{\operatorname{Id}}
\hypersetup{pdftitle={Score Learning for Riemannian Diffusion Models via Malliavin Calculus},pdfauthor={Yusuke Morimoto}}
\title{Score Learning for Riemannian Diffusion Models\\via Malliavin Calculus}
\author{Yusuke MORIMOTO\thanks{
  Department of Mathematical Engineering,
  Musashino University, Tokyo, Japan.\\
  E-mail: \href{mailto:y-morimoto@musashino-u.ac.jp}
  {\texttt{y-morimoto@musashino-u.ac.jp}}
}}
\date{}
\begin{document}
\maketitle

\begin{abstract}
Riemannian diffusion models extend Euclidean diffusion models to manifolds. This allows us to generate samples that respect the geometry and symmetries of the data.
These models learn the score, defined as the logarithmic gradient of the marginal density of the forward process.
Denoising score matching uses the logarithmic gradient of the transition density as a training target. However, transition densities on manifolds are generally unavailable in closed form, so these targets are difficult to compute.
We formulate a Bismut-type score representation on Riemannian manifolds using Malliavin calculus and use it to construct training targets.
We give a general algorithm for computing targets for a geodesic random walk (GRW) using automatic differentiation (AutoDiff). Under suitable assumptions, we show that their conditional expectation equals the score of the GRW distribution.
Finally, we evaluate the method numerically on the sphere $S^2$, the rotation group $SO(3)$, and the manifold of symmetric positive definite matrices $\mathrm{SPD}(r)$.
\end{abstract}

\section{Introduction}\label{sec:introduction}
Diffusion models perform well on generative tasks in Euclidean spaces, such as image generation~\citep{ho2020denoising,song2021score}.
\citet{song2021score} describe these models through a forward SDE that adds noise to data and its time reversal.
The drift of the reverse-time SDE contains the score of the marginal density of the forward process. Learning this score allows us to generate samples from noise.
Riemannian diffusion models extend this framework to manifolds and account for data geometry and symmetries, for example, when generating spherical locations or rotations~\citep{debortoli2022riemannian,lou2023scaling}.

The main difficulty is learning the score required by the reverse SDE.
In standard Euclidean diffusion models, a linear forward SDE gives a closed-form transition density. Its logarithmic gradient serves as a training target for denoising score matching (DSM)~\citep{song2021score,vincent2011connection}.
On Riemannian manifolds, transition densities are usually unavailable in closed form, so these targets are difficult to compute.
Previous studies use heat-kernel approximations to obtain the conditional score. Another option is implicit score matching (ISM), which does not require a training target~\citep{debortoli2022riemannian,lou2023scaling,kolee2026pinn}.

Even without a closed-form transition density, Malliavin calculus gives a conditional expectation representation of the score through a Bismut-type formula~\citep{nualart2018}.
This representation involves the Malliavin derivative and its adjoint, the Skorokhod integral.
For nonlinear forward SDEs in Euclidean spaces, \citet{mirafzali2025malliavin} express these quantities in terms of first- and second-order variational processes and use the resulting expression as a training target.

We apply this approach to forward processes on Riemannian manifolds.
We give a Bismut-type representation of the marginal score and use it to construct targets for score learning.

We also show how to compute these targets with automatic differentiation (AutoDiff).
AutoDiff computes derivatives of an implemented function by applying the chain rule to the operations in its computational graph~\citep{baydin2018automatic}.
The Malliavin derivative is defined on an infinite-dimensional Wiener space, whereas a geodesic random walk (GRW) approximation depends on finitely many Gaussian variables.
Under suitable regularity and integrability assumptions, we show that partial derivatives with respect to these variables are the coefficients of the Malliavin derivative of the GRW approximation.
We compute these derivatives and the weight divergence in the Skorokhod integral with AutoDiff.
The resulting target is conditionally unbiased for the score of the GRW distribution (Sections~\ref{sec:autodiff}--\ref{sec:theory}, Theorem~\ref{thm:finite}).
This reduces the work needed to derive and implement variational equations and higher-order derivative formulas for each model.
We give explicit constructions on $S^2$, $SO(3)$, and $\mathrm{SPD}(r)$ and evaluate them in score learning and generation experiments.

\section{Related Work}\label{sec:related}
\paragraph{Riemannian diffusion models and score matching.}
\citet{debortoli2022riemannian} extend the forward process and its time reversal to Riemannian manifolds.
The drift of the reverse-time SDE contains the score, defined as the Riemannian gradient of the log marginal density. As in Euclidean spaces, this score must be learned for generation.
They use GRWs for discretization and introduce DSM and ISM for score learning, with and without training targets, respectively.
\citet{huang2022riemannian} also formulate continuous-time diffusion models on Riemannian manifolds. They relate variational likelihood maximization to Riemannian score matching and give methods for computing the Riemannian divergence.
We follow this framework with Brownian motion as the forward process.
Sections~\ref{sec:forward-reverse} and~\ref{sec:score-matching} describe the SDEs and learning objectives.
Riemannian flow matching provides a complementary ODE-based approach
to generative modeling on manifolds by learning velocity fields
\citep{chen2024flow}.
Our focus is instead on training targets for the marginal score
of a prescribed forward diffusion.

\paragraph{Training targets from heat-kernel evaluation and approximation.}
\citet{debortoli2022riemannian} approximate the conditional score for DSM using heat-kernel eigenfunction expansions and Varadhan's short-time asymptotic formula.
The first method requires eigenfunctions for each manifold and numerical evaluation of a series. The accuracy of the short-time approximation depends on the evaluation time.
\citet{lou2023scaling} combine heat-kernel representations on Riemannian symmetric spaces to apply DSM in higher dimensions.
\citet{kolee2026pinn} solve the heat equation with a physics-informed neural network (PINN), starting from a short-time approximation, and differentiate the approximate log-heat kernel to obtain the conditional score.
We address the same difficulty with a Bismut-type score representation for training targets (Section~\ref{sec:method}).

\paragraph{Score representations via Malliavin calculus.}
\citet{elworthy1994formulae} give derivative formulas for diffusion semigroups on manifolds and corresponding logarithmic heat-kernel derivatives.
Malliavin integration by parts expresses derivatives along vector fields through the Malliavin derivative and constructs weights using its adjoint~\citep{bismut1984,watanabe1984,kusuoka2003}.
See \citet{taniguchi1983} for manifold-valued Wiener functionals and \citet{nualart2018} for conditional expectation representations of logarithmic density derivatives.
\citet{mirafzali2025malliavin,mirafzali2025approach} write these formulas using first- and second-order variational processes for nonlinear SDEs in Euclidean spaces and use them for score learning.
\citet{pidstrigach2025} use Malliavin weights to learn scores without closed-form transition densities and compute their weights by differentiating discretized paths. Their Appendix~B gives a marginal-score objective and discusses an extension to manifolds.
Here we specify the metric adjoint, tangent-space covariance, Riemannian divergence correction, and gradient reconstruction, and prove conditional unbiasedness for a fixed GRW under the stated assumptions. We implement this construction on three manifolds.
Sections~\ref{sec:autodiff}--\ref{sec:theory} give the numerical construction and its justification.
Supplementary Sections~\ref{app:supp:setting}--\ref{app:supp:finite} give the definitions and proofs.

\section{Riemannian Diffusion Models}\label{sec:background}
\subsection{Forward Process and Reverse SDE}\label{sec:forward-reverse}
Let $(\M,g)$ be a smooth $n$-dimensional Riemannian manifold without boundary. For an embedded representation, write $\R^N$ for the ambient space.
All densities are with respect to Riemannian volume. We write $\grad$, $\diver_g$, and $\Delta_\M=\diver_g\grad$ for the gradient, divergence, and Laplace--Beltrami operator associated with $g$.

We add noise to the data distribution $p_0$ through the forward process
\begin{equation}
 dX_t=\sigma\,dB_t^\M,\quad X_0\sim p_0,
 \quad 0\le t\le T
 \label{eq:forward-sde}
\end{equation}
where $\sigma>0$ is constant. The process $X_t$ is Riemannian Brownian motion with generator
$\sigma^2\Delta_\M/2$. 
Write $p_t$ for its marginal density and $s_t(x)=\grad\log p_t(x)\in T_x\M$ for its score.

Time reversal, under the hypotheses of \citet[Theorem~1]{debortoli2022riemannian}, is described by the reverse SDE
\begin{equation}
 \begin{aligned}
 dY_t&=\sigma^2s_{T-t}(Y_t)\,dt+\sigma\,d\overline B_t^\M,\\
 Y_0&\sim p_T,\quad 0\le t\le T.
 \end{aligned}
 \label{eq:reverse-sde}
\end{equation}
where $\overline B^\M$ is the Riemannian Brownian motion driving the reverse process.
The marginal density of $Y_t$ is $p_{T-t}$.
To generate samples, we approximate the score with a tangent-vector-valued network $s_\theta(t,x)$ and simulate the reverse SDE.

\subsection{Score Learning with DSM and ISM}\label{sec:score-matching}\label{sec:dsm-teacher}
Suppose a training target $S_t\in T_{X_t}\M$ satisfies $\E[|S_t|_g^2]<\infty$ and
\begin{equation}
 \E[S_t\mid X_t]=s_t(X_t) \quad\text{a.s.}
 \label{eq:score-conditional}
\end{equation}
and assume $\E[|s_\theta(t,X_t)|_g^2]<\infty$.
The same conditional expectation calculation as in the proof of Supplementary Proposition~\ref{app:prop:regression} gives
\begin{equation}
 \begin{aligned}
 \E[|s_\theta(t,X_t)-S_t|_g^2]
 &=\E[|s_\theta(t,X_t)-s_t(X_t)|_g^2]\\
 &\quad+\E[|S_t-s_t(X_t)|_g^2]
 \end{aligned}
 .
 \label{eq:dsm-jensen}
\end{equation}
The second term on the right does not depend on $\theta$. Thus, within the same network family, regression against the target is equivalent to approximation of the marginal score.
DSM uses $S_t=\grad_x\log p_{t|0}(X_t|X_0)$ under suitable regularity and integrability conditions~\citep{vincent2011connection,debortoli2022riemannian}; see Supplementary Section~\ref{app:supp:manifold-forward}.
We instead construct targets satisfying \eqref{eq:score-conditional} from Malliavin calculus (Sections~\ref{sec:method}--\ref{sec:theory}).

ISM uses integration by parts to replace the inner product with the unknown score by the network divergence~\citep[Section~3.4 and Appendix~J]{debortoli2022riemannian}.
Under the required integrability conditions and when the boundary terms vanish,
\begin{equation}
 \mathcal L_{\mathrm{ISM},t}(\theta)
 =\E\!\left[\tfrac12|s_\theta(t,X_t)|_g^2
       +\diver_g s_\theta(t,X_t)\right]
 \label{eq:ism-loss}
\end{equation}
differs from $\tfrac12\E[|s_\theta(t,X_t)-s_t(X_t)|_g^2]$ by a constant independent of $\theta$.
ISM does not require a target, but training requires the network divergence and its derivatives with respect to the network parameters.
Stochastic trace estimation adds variance.

\subsection{Geodesic Random Walk}\label{sec:grw-discretization}
We use a common family of smooth vector fields $V_1,\ldots,V_L$ for the GRW noise and score reconstruction. Choose a moving Parseval frame, meaning that
\begin{equation}
 \sum_{\ell=1}^Lg_x(v,V_\ell(x))V_\ell(x)=v,
 \qquad v\in T_x\M.
 \label{eq:reconstruction}
\end{equation}
Such global finite families exist (Supplementary Proposition~\ref{app:prop:reconstruction-fields}).
Set $d=L$ and $u(x)z=\sum_{\ell=1}^Lz_\ell V_\ell(x)$.
With the Euclidean and Riemannian inner products defining the adjoint, \eqref{eq:reconstruction} gives $u(x)u(x)^*=\Id_{T_x\M}$: standard Gaussian inputs become isotropic Gaussian tangent vectors.
The same identity gives $\grad f=\sum_\ell(V_\ell f)V_\ell$.
The GRW discretization follows \citet[Section~3.3, Algorithm~1]{debortoli2022riemannian}.

Divide $[0,T]$ into $m\ge1$ intervals with common step size $\Delta=T/m$ and grid $t_k=k\Delta$ ($k=0,\ldots,m$).
Draw independent $Z_k\sim N(0,I_d)$ ($k=1,\ldots,m$) and set
\begin{equation}
 X_{t_k}^\Delta
 =\Exp_{X_{t_{k-1}}^\Delta}\!\left(\sigma\sqrt\Delta\,
 u(X_{t_{k-1}}^\Delta)Z_k\right),\quad X_0^\Delta=X_0
 \label{eq:grw}
\end{equation}
The $Z_k$ are independent of $X_0$. We assume geodesic completeness so that $\Exp_x$ is defined on the entire tangent space.
Thus the tangent increment is $\sigma\sqrt\Delta\sum_\ell (Z_k)_\ell V_\ell(X_{t_{k-1}}^\Delta)$.
On $S^2$, $V_\ell=P e_\ell$ gives $u=P$ and $d=L=3$.
On $SO(3)$ and $\mathrm{SPD}(r)$, use the orthonormal frames in Section~\ref{sec:manifold-teachers}, with $d=L=3$ and $d=L=r(r+1)/2$, respectively.

If $t\in(0,T]$ is not a grid point, we truncate the last interval at $t$.
There are $m_t=\lceil t/\Delta\rceil$ steps, and the Gaussian input $Z=(Z_1,\ldots,Z_{m_t})$ has total dimension $q=d\,m_t$.
For the final truncated interval, the noise scale in
\eqref{eq:grw} is $\sigma\sqrt{t-(m_t-1)\Delta}$.
Let $F_t^\Delta(x_0,z)$ be the GRW value at time $t$ for initial value $x_0$ and input $z$. For random inputs,
\begin{equation}
 X_t^\Delta=F_t^\Delta(X_0,Z),\qquad
 Z\sim N(0,I_q)
 \label{eq:endpoint}
\end{equation}
Differentiating $z\mapsto F_t^\Delta(x_0,z)$ is the first step in the target computation in Section~\ref{sec:autodiff}.
When the law of $X_t^\Delta$ has a density, denote it by $p_t^\Delta$.
Supplementary Section~\ref{app:supp:autodiff-justification} gives the partition, GRW construction, and differentiation conditions.
Section~\ref{app:supp:covering-justification} gives the regularity conditions on the weights.

\section{Constructing Training Targets via Malliavin Calculus}\label{sec:method}
We use Malliavin integration by parts to construct targets with the conditional-mean property in Section~\ref{sec:score-matching}, and compute them for a GRW using AutoDiff.

\subsection{The Malliavin Derivative and Its Adjoint}\label{sec:malliavin-basics}
The Malliavin derivative $D$ describes how a random variable, viewed as a functional of Brownian motion, changes when the path is perturbed.
Let $W$ be the standard $\R^d$-valued Brownian motion driving the forward process. We view $X_t$ as a function of $X_0$ and the path of $W$ (Supplementary Section~\ref{app:supp:manifold-forward}).
We assume $W$ is independent of $X_0$ and differentiate the path with the initial value fixed.

We perturb the path as $W+\varepsilon h$, with $h$ in the Cameron--Martin space $H$.
This is the space of absolutely continuous paths with $h(0)=0$ and $\dot h\in L^2([0,T];\R^d)$, with inner product $\langle h,k\rangle_H=\int_0^T\langle\dot h_s,\dot k_s\rangle_{\R^d}\,ds$.
Write $W(h)=\int_0^T\dot h_s\cdot dW_s$.
For a smooth cylindrical random variable $F=f(W(h_1),\ldots,W(h_r))$ satisfying Supplementary Definition~\ref{app:def:malliavin}, define
\begin{equation}
 DF=\sum_{j=1}^r(\partial_jf)(W(h_1),\ldots,W(h_r))h_j
 \label{eq:malliavin-derivative-main}
\end{equation}
Its path derivative in direction $h$ is 
$$\left.\frac{d}{d\varepsilon}F(W+\varepsilon h)\right|_{\varepsilon=0}=\langle DF,h\rangle_H.$$

Extend this derivative to random variables depending on $X_0$, with $X_0$ fixed, and take its closure.
We denote the domain by $\mathbb D^{1,2}$; its elements satisfy $F\in L^2(\Omega)$ and $DF\in L^2(\Omega;H)$ (Supplementary Definition~\ref{app:def:malliavin-sobolev}).

The adjoint $D^*$ of the Malliavin derivative, also called the Skorokhod integral, is defined by the duality relation
\begin{equation}
 \E[F D^*u]=\E[\langle DF,u\rangle_H],\quad
 F\in\mathbb D^{1,2},\ u\in\Dom(D^*)
 \label{eq:malliavin-duality-main}
\end{equation}
We use this relation for integration by parts in the next section.
Supplementary Lemma~\ref{app:lem:skorokhod-product} gives the product formula.

\subsection{A Malliavin--Bismut Formula on Manifolds}\label{sec:continuous-score}
Our target is $\grad\log p_t$, which appears in the reverse SDE.
Use the Parseval fields from Section~\ref{sec:grw-discretization} to recover it from directional derivatives:
$\grad\log p_t=\sum_\ell(V_\ell\log p_t)V_\ell$.
For reconstruction, only \eqref{eq:reconstruction} is needed; these fields need not coincide with those generating the GRW noise.

To obtain the score in direction $V$, we relate a noise perturbation to $V(X_t)$.
The manifold-valued Malliavin derivative $DX_t:H\to T_{X_t}\M$ is defined through the chain rule for smooth test functions.
Its covariance is $\gamma_t=DX_t\circ(DX_t)^*$, where the adjoint uses the inner product on $H$ and the metric $g$.
Under Supplementary Assumption~\ref{app:ass:covariance},
\begin{equation}
 \begin{aligned}
 &u_t^V=(DX_t)^*\bigl(\gamma_t^{-1}(V(X_t))\bigr),\\
 &DX_t(u_t^V)=V(X_t)
 \end{aligned}
 \label{eq:continuous-cover-main}
\end{equation}
We call $u_t^V$ a covering vector field.
Duality \eqref{eq:malliavin-duality-main} and the divergence theorem give the following score representation. The proof is in Supplementary Section~\ref{app:supp:continuous}.

\begin{theorem}[Malliavin--Bismut formula on a Riemannian manifold]\label{thm:continuous}
Fix $t>0$. Suppose $X_t$ has a positive $C^1$ density $p_t$ and satisfies Supplementary Assumption~\ref{app:ass:covariance}.
For each $V_\ell$ in \eqref{eq:reconstruction}, assume $u_t^{V_\ell}\in\Dom(D^*)$ and $\diver_gV_\ell(X_t)\in L^1(\Omega)$. Then
\begin{equation}
 \begin{aligned}
 &S_t^{V_\ell}=-D^*u_t^{V_\ell}-\diver_gV_\ell(X_t),\\
 &\E[S_t^{V_\ell}\mid X_t]=V_\ell\log p_t(X_t)\quad\text{a.s.}
 \end{aligned}
 \label{eq:continuous-score-main}
\end{equation}
and the tangent-vector-valued random variable
\begin{equation}
 \begin{aligned}
 &S_t=\sum_{\ell=1}^L S_t^{V_\ell}V_\ell(X_t),\\
 &\E[S_t\mid X_t]=\grad\log p_t(X_t)\quad\text{a.s.}
 \end{aligned}
 \label{eq:continuous-vector-teacher}
\end{equation}
satisfies $\E[|S_t|_g]<\infty$.
\end{theorem}

The correction $-\diver_gV_\ell$ comes from integration by parts with respect to Riemannian volume. It vanishes for constant vector fields in Euclidean space.
If $\E[|S_t|_g^2]<\infty$, we can use $S_t$ as the target in Section~\ref{sec:dsm-teacher}.
Supplementary Corollary~\ref{app:cor:continuous-vector} gives the vector reconstruction.

\subsection{Computing Targets with AutoDiff}\label{sec:autodiff}
We differentiate the GRW with respect to its Gaussian input, construct the weight from the adjoint and $\gamma_t^\Delta$, and compute its divergence to obtain the target.
Supplementary Section~\ref{app:supp:matrix-implementation} gives the algorithm.

Let $F_t^\Delta:\M\times\R^q\to\M$ be the GRW map up to time $t$.
Fix $x_0$ and the time partition. At a point of differentiability in $z$, define the derivative in direction $u\in\R^q$ by
\begin{equation}
 \begin{aligned}
 D_zF_t^\Delta(x_0,z)(u)
 &:=\left.\frac{d}{d\varepsilon}
 F_t^\Delta(x_0,z+\varepsilon u)\right|_{\varepsilon=0}\\
 &\in T_{F_t^\Delta(x_0,z)}\M
 \end{aligned}
 \label{eq:autodiff-malliavin}
\end{equation}
This is the velocity of a curve on $\M$.
After differentiation, substitute $(x_0,z)=(X_0,Z)$ and write $D_zX_t^\Delta:=D_zF_t^\Delta(X_0,Z):\R^q\to T_{X_t^\Delta}\M$.
For the standard basis $e_j$ of $\R^q$, write $\partial_jf(z):=D_zf(z)(e_j)$ and $D_zf(z)(v)=\sum_jv_j\partial_jf(z)$.
We use this notation for both $F_t^\Delta(x_0,\cdot)$ and the weight $U$ below (Supplementary Section~\ref{app:supp:autodiff-justification}).

AutoDiff computes the partial derivatives $\partial_jF_t^\Delta(x_0,z)$.
Represent the $j$th component of the full Gaussian input $Z\in\R^q$ as $\langle Z,e_j\rangle_{\R^q}=W(h_j)$ for an orthonormal family $h_j$ in $H$.
Under the conditions of Supplementary Proposition~\ref{app:prop:AD},
\begin{equation}
 DX_t^\Delta(h)
 =\sum_{j=1}^q\partial_jF_t^\Delta(X_0,Z)
      \langle h_j,h\rangle_H
 \label{eq:ad-malliavin-coordinates-main}
\end{equation}
Thus, the partial derivatives computed by AutoDiff are the coefficients of the Malliavin derivative.

Set $x=X_t^\Delta$. Define the adjoint $(D_zX_t^\Delta)^*:T_x\M\to\R^q$ using the Euclidean inner product and $g_x$:
\begin{equation}
 g_x(D_zX_t^\Delta(u),v)
 =\langle u,(D_zX_t^\Delta)^*(v)\rangle_{\R^q}
 \label{eq:discrete-adjoint-main}
\end{equation}
for all $u\in\R^q$ and $v\in T_x\M$.
This is the adjoint of a finite-dimensional linear map for each sample. It is distinct from the Skorokhod integral $D^*$ on Wiener space.

Choose an orthonormal frame $E_1,\ldots,E_n$ of $T_x\M$.
Write $[L]$ for the matrix of $L:\R^q\to T_x\M$ and $[v]$ for the coordinate vector of $v\in T_x\M$:
$L(e_j)=\sum_i[L]^i_jE_i$ and $v=\sum_i[v]^iE_i$.
In orthonormal bases, $[(D_zX_t^\Delta)^*]=[D_zX_t^\Delta]^\top$ (Supplementary Section~\ref{app:supp:matrix-conventions}).

Define the tangent-space covariance operator $\gamma_t^\Delta$ and its matrix $[\gamma_t^\Delta]$ by
\begin{equation}
 \begin{aligned}
 \gamma_t^\Delta
 &=D_zX_t^\Delta\circ(D_zX_t^\Delta)^*:T_x\M\to T_x\M,\\
 [\gamma_t^\Delta]
 &=[D_zX_t^\Delta][D_zX_t^\Delta]^\top
 \end{aligned}
 \label{eq:discrete-covariance-main}
\end{equation}
Equation~\eqref{eq:ad-malliavin-coordinates-main} and orthonormality of the $h_j$ give $\gamma_t^\Delta=DX_t^\Delta\circ(DX_t^\Delta)^*$.
Under Supplementary Assumption~\ref{app:ass:covariance}, choose the covering weight $U_t^{\Delta,V}\in\R^q$ for $V(x)$ as
\begin{equation}
 \begin{aligned}
 U_t^{\Delta,V}
 &=(D_zX_t^\Delta)^*\bigl((\gamma_t^\Delta)^{-1}(V(x))\bigr)\\
 &=[D_zX_t^\Delta]^\top[\gamma_t^\Delta]^{-1}[V(x)]
 \end{aligned}
 \label{eq:discrete-cover}
\end{equation}
It satisfies $D_zX_t^\Delta(U_t^{\Delta,V})=V(x)$.
In the implementation, we solve $[\gamma_t^\Delta]c=[V(x)]$ and compute $U_t^{\Delta,V}=[D_zX_t^\Delta]^\top c$.

The weight does not depend on the tangent frame.
Supplementary Section~\ref{app:supp:matrix-implementation} gives the simultaneous solve for all directions. Step~3 in Section~\ref{app:supp:covering-justification} identifies the covering and proves frame invariance.

We apply \eqref{eq:continuous-score-main} and \eqref{eq:continuous-vector-teacher} to $X_t^\Delta$.
From \eqref{eq:discrete-cover}, set $u_t^{\Delta,V}=\sum_{j=1}^q\langle U_t^{\Delta,V},e_j\rangle_{\R^q}h_j\in H$.
Supplementary equation~\eqref{app:eq:finite-cover-identification} gives $u_t^{\Delta,V}=(DX_t^\Delta)^*((\gamma_t^\Delta)^{-1}(V(X_t^\Delta)))$.
This is the covering in \eqref{eq:continuous-cover-main} for $X_t^\Delta$, so $DX_t^\Delta(u_t^{\Delta,V})=V(X_t^\Delta)$.

The same derivative convention gives $D_zU_t^{\Delta,V}:\R^q\to\R^q$. In standard bases,
\begin{equation}
 \diver_ZU_t^{\Delta,V}
 =\sum_{j=1}^q[D_zU_t^{\Delta,V}]^j_j
 =\operatorname{tr}([D_zU_t^{\Delta,V}])
 \label{eq:directional-divergence-main}
\end{equation}
To compute this trace directly, we sum the $j$th components of the directional derivatives $D_zU_t^{\Delta,V}(e_j)$ obtained by AutoDiff.
Since $U_t^{\Delta,V}$ uses first derivatives of the GRW map, its divergence generally involves second derivatives with respect to the Gaussian input.
AutoDiff differentiates the full weight, including its dependence on $Z$ through the GRW value and derivatives, metric, frame, vector fields, and linear solve.
Step~4 in Supplementary Section~\ref{app:supp:matrix-implementation} gives the computation for all directions.

Supplementary Assumption~\ref{app:ass:finite} requires each component of the weight to belong to $\mathbb D^{1,2}$.
Then $u_t^{\Delta,V}\in\Dom(D^*)$, and Supplementary equation~\eqref{app:eq:adjoint-product-supp} and Lemma~\ref{app:lem:gaussian-div} give
\[
 D^*u_t^{\Delta,V}
 =(U_t^{\Delta,V})^\top Z-\diver_ZU_t^{\Delta,V}
\]
Substitution into the general formula yields
\begin{equation}
 \begin{aligned}
 S_t^{\Delta,V}
 &=-(U_t^{\Delta,V})^\top Z+\diver_ZU_t^{\Delta,V}
-\diver_gV(X_t^\Delta),\\
 S_t^\Delta
 &=\sum_{\ell=1}^LS_t^{\Delta,V_\ell}V_\ell(X_t^\Delta)
 \end{aligned}
 \label{eq:teacher}
\end{equation}
Section~\ref{sec:manifold-teachers} gives the manifold divergences $\diver_gV$.
For Euclidean Brownian motion, this gives the usual Gaussian target $-(X_t^\Delta-X_0)/(\sigma^2t)$ (Supplementary Section~\ref{app:supp:finite-unbiasedness}).
In the reported experiments, we use covariance regularization and
Rademacher Hutchinson estimation for the weight divergence;
see Supplementary Section~\ref{app:supp:numerical-options} and
Table~\ref{tab:audited-settings}.

\section{Conditional Unbiasedness and Score Learning}\label{sec:theory}
Applying Theorem~\ref{thm:continuous} to the preceding computation gives the following result.

\begin{theorem}[Conditional unbiasedness for the GRW score]\label{thm:finite}
Fix $\Delta=T/m$ and $t\in(0,T]$. Let $V_1,\ldots,V_L$ be smooth vector fields satisfying \eqref{eq:reconstruction}.
Suppose $X_t^\Delta$ has a positive $C^1$ density $p_t^\Delta$ and satisfies Supplementary Assumption~\ref{app:ass:covariance}.
Assume that the GRW map is $C^2$ in its Gaussian input for $p_0$-a.e.\ initial value and $\E\|D_zX_t^\Delta\|_{\mathrm{HS}}^2<\infty$.
For each $V_\ell$, assume the components of $U_t^{\Delta,V_\ell}$ belong to $\mathbb D^{1,2}$ and $\diver_gV_\ell(X_t^\Delta)\in L^2(\Omega)$ (Supplementary Assumption~\ref{app:ass:finite}).
Then the target in \eqref{eq:teacher} satisfies $\E[|S_t^\Delta|_g^2]<\infty$ and
\begin{equation}
 \E[S_t^\Delta\mid X_t^\Delta]
 =\grad\log p_t^\Delta(X_t^\Delta)\quad\text{a.s.}
 \label{eq:vector-mean}
\end{equation}
\end{theorem}

For a fixed partition, the theorem identifies the conditional mean of the unregularized target, given $X_t^\Delta$, with the score of that GRW law. The proof is in Supplementary Lemma~\ref{app:lem:gaussian-div} and Theorem~\ref{app:thm:finite}. The experiments regularize the covariance, which changes the weight and can introduce bias. Section~\ref{app:supp:grw-assumptions} checks the geometric conditions and states the remaining density and moment assumptions; Section~\ref{app:supp:covariance-diagnostics} reports numerical diagnostics. Convergence to the continuous-time score as the partition is refined is a separate question.

Set $s_t^\Delta=\grad\log p_t^\Delta$ and train the tangent-vector-valued network $s_\theta(t,x)\in T_x\M$ with
\begin{equation}
 \mathcal L(\theta)=\E\!\left[
 w(t)|s_\theta(t,X_t^\Delta)-S_t^\Delta|_g^2\right],
 \quad w(t)>0
 \label{eq:training-loss}
\end{equation}
The expectation is over training times, initial data, and Gaussian inputs.
Under the conditions in Supplementary Section~\ref{app:supp:covering-justification}, Theorem~\ref{thm:finite} and \eqref{eq:dsm-jensen} show that minimizing this loss is equivalent, within the same network family, to minimizing the weighted mean squared error to the GRW score $s_t^\Delta$.

To relate this to the continuous-time score $s_t=\grad\log p_t$, fix $t>0$ and write $\|v\|_{L^2(p_t^\Delta)}^2=\E[|v(X_t^\Delta)|_g^2]$.
If $s_\theta(t,\cdot)$, $s_t^\Delta$, and $s_t$ belong to this space, then
\begin{equation}
 \begin{aligned}
 &\lVert s_\theta(t,\cdot)-s_t\rVert_{L^2(p_t^\Delta)}\\
 \le &\lVert s_\theta(t,\cdot)-s_t^\Delta\rVert_{L^2(p_t^\Delta)}
 +\lVert s_t^\Delta-s_t\rVert_{L^2(p_t^\Delta)}
 \end{aligned}
 \label{eq:score-error-decomposition}
\end{equation}
The first term is the learning error for the GRW score. The second is the score approximation error due to discretization.

\section{Explicit Targets on Specific Manifolds}\label{sec:manifold-teachers}
To compute \eqref{eq:teacher}, we specify vector fields satisfying \eqref{eq:reconstruction} and their divergences.
We use the same AutoDiff procedure for $\diver_ZU$.
Supplementary Section~\ref{app:supp:matrix-implementation} gives the common matrix and directional-derivative computations.
Sections~\ref{app:supp:sphere-frame}--\ref{app:supp:spd-frame} give the frames, tangent-vector coordinates, target reconstruction, and derivations below.

\subsection{The Sphere $S^2$}
On $S^2\subset\R^3$ with its standard metric, set $P(x)=I-xx^\top$ and use
\begin{equation}
 V_\ell(x)=P(x)e_\ell,\qquad
 \diver_gV_\ell(x)=-2x_\ell,\quad \ell=1,2,3
 \label{eq:sphere-fields}
\end{equation}
These fields are global. A two-dimensional local orthonormal frame represents the linear system with coefficient matrix $[\gamma_t^\Delta]$.
The resulting weights are independent of this local frame.

\subsection{The Rotation Group $SO(3)$}
Let $\mathfrak{so}(3)=\{A\in\R^{3\times3}:A^\top=-A\}$ and define the Frobenius inner product by $\langle A,B\rangle_F=\operatorname{tr}(A^\top B)$.
Equip $SO(3)$ with the bi-invariant metric $g_R(RA,RB)=\langle A,B\rangle_F$.
For a Frobenius-orthonormal basis $E_1,E_2,E_3$ of $\mathfrak{so}(3)$,
\begin{equation}
 V_\ell(R)=RE_\ell,\qquad \diver_gV_\ell(R)=0,
 \quad \ell=1,2,3
 \label{eq:so3-fields}
\end{equation}
is a global orthonormal frame. We also compute the noise-space divergence $\diver_ZU$.

\subsection{Symmetric Positive Definite Matrices}
For $\mathrm{SPD}(r)$, the dimension is $n=r(r+1)/2$.
Use the affine-invariant metric $g_X(H,K)=\operatorname{tr}(X^{-1}HX^{-1}K)$.
Let $X=LL^\top$ be the Cholesky decomposition, where $L$ is lower triangular with positive diagonal.
The matrices $E_{ii}=e_ie_i^\top$ and $E_{ij}=(e_ie_j^\top+e_je_i^\top)/\sqrt2$ ($i<j$) form a Frobenius-orthonormal basis of the symmetric matrices.
The fields $V_\ell(X)=LE_\ell L^\top$ form a global orthonormal frame, and
\begin{equation}
 \diver_gV_{ii}=\frac{r+1-2i}{2},\qquad
 \diver_gV_{ij}=0\quad(i<j)
 \label{eq:spd-example-divergence}
\end{equation}
gives the correction in \eqref{eq:teacher}.

\section{Experiments}\label{sec:experiments}
We evaluate Riemannian diffusion models trained with Malliavin targets on Earth data on $S^2$, a synthetic distribution on $SO(3)$, and conditional NYC Taxi data on $\mathrm{SPD}(10)$.
We compare against Varadhan's short-time approximation (Varadhan) and ISM.
On $S^2$, we also use targets from a heat-kernel eigenfunction expansion (Spectrum).

\label{sec:implementation}
Our implementation adds Malliavin target computation to the public code of \citet{debortoli2022riemannian}.\footnote{\url{https://github.com/oxcsml/riemannian-score-sde}}
We use JAX~\citep{jax2018github} for AutoDiff and the JAX-compatible version of Geomstats~\citep{miolane2020geomstats} for geometric operations.\footnote{\url{https://github.com/oxcsml/geomstats}}

On $S^2$ and $SO(3)$, we compare the exponential factor $\exp(-\lambda_{\mathrm{time}}t)$ in the loss with $\lambda_{\mathrm{time}}\in\{0,5\}$.
This factor multiplies each method's base loss coefficient. On Earth and $SO(3)$, that coefficient is $1-e^{-B(t)}$ for target-based losses and $\beta(t)$ for ISM, where $\beta=\sigma^2$ and $B(t)=\int_0^t\beta(u)\,du$; on Taxi it is $\beta(t)$ for both. Thus equal $\lambda_{\mathrm{time}}$ does not imply equal total time weights. Supplementary Section~\ref{app:audited-settings} specifies the schedules and their use in each GRW step.

\begin{figure}[tbp]
\centering
\includegraphics[width=\textwidth]{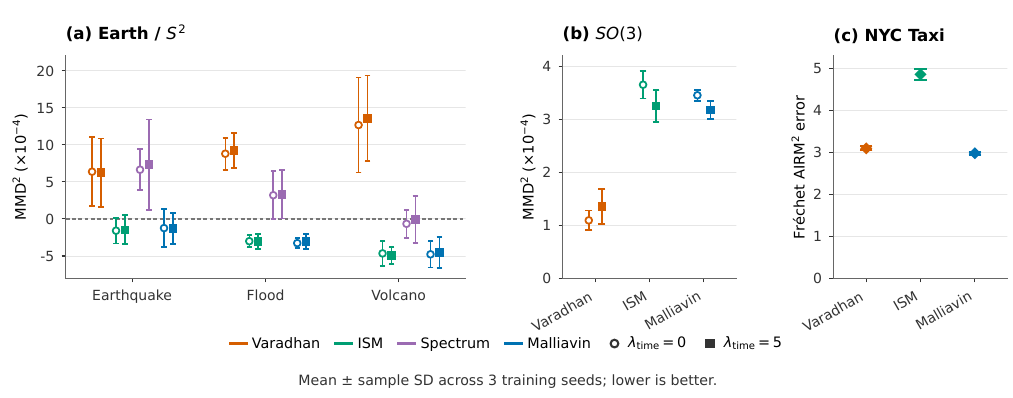}
\caption{Generation performance. Points and error bars show means and sample standard deviations across three training seeds. (a) Earth and (b) $SO(3)$ MMD$^2$; (c) NYC Taxi squared AIRM error of the Fr\'echet mean. Smaller discrepancies are better. In (a) and (b), circles denote $\lambda_{\mathrm{time}}=0$ and squares denote 5 in the exponential factor. The U-statistic estimates in (a) and (b) can be negative; differences near zero do not establish a ranking. Panel (c) compares Varadhan, ISM, and Malliavin on an axis starting at zero. Values appear in Supplementary Tables~\ref{tab:earth-mmd} and~\ref{tab:so3-generation} and Table~\ref{tab:taxi-final}.}
\label{fig:metric-comparison}
\end{figure}

Each setting is trained for 100,000 updates with seeds $0,1,2$.
For the generation metrics, we report means and sample standard deviations across these three seeds.
We use MMD$^2$ and bidirectional nearest-neighbor (NN) distances to compare distributions, and the squared AIRM error of the Fr\'echet mean for conditional prediction on NYC Taxi.
Figure~\ref{fig:metric-comparison} compares representative metrics.
Supplementary Sections~\ref{app:supp:earth}--\ref{app:supp:taxi} give the data, training and generation settings, and metric definitions.

\subsection{Generating Earth Data on $S^2$}
\label{sec:earth-results}
We represent Earthquake, Flood, and Volcano locations as points on the unit sphere $S^2$.
For all four methods and both exponential-factor settings, we generate 16,384 points per run. We compute MMD$^2$ using a Gaussian kernel based on chordal distance, and bidirectional NN distances using spherical geodesic distance.
The reference pool includes training observations; evaluation uses 2,000 observations for Earthquake and Flood, and all 827 for Volcano. These MMD and NN results measure reproduction of the observed distribution, rather than held-out performance.
Figure~\ref{fig:metric-comparison}(a) shows MMD$^2$; Supplementary Section~\ref{app:supp:earth} gives all values and spherical visualizations.

Malliavin and ISM have MMD$^2$ estimates near zero, whereas Varadhan has larger positive estimates. We do not rank the negative estimates as negative population discrepancies.
On Volcano, Malliavin with $\lambda_{\mathrm{time}}=0$ has the smallest mean NN distance in both directions. The effect of time weighting depends on the data and metric.
On Earthquake, direct comparison with a truncated spectral reference gives learned-score relative RMSEs of $0.0441$, $0.0328$, and $0.1030$ at $t=0.1,0.3,0.7$ for Malliavin with fixed $\lambda_{\mathrm{time}}=5$. With $\lambda_{\mathrm{time}}=0$, the values are $0.1372$, $0.0534$, and $0.0760$. Supplementary Section~\ref{app:supp:additional-accuracy} gives the reference computation and comparison methods. A separate four-path, regularized-target comparison at $t=0.7$ gives $3.6311\%$ relative RMSE between 800 and 1,600 steps after parallel transport (Section~\ref{app:supp:step-refinement}); it measures a difference between partitions, not an error against the continuous-time score.

\subsection{Generation on $SO(3)$}
\label{sec:so3-results}
We compare Malliavin, Varadhan, and ISM on a common synthetic target distribution with both exponential-factor settings.
Each run generates 16,384 rotations using EMA parameters and a 100-step reverse GRW.
We draw a common fresh reference sample from the target and select 2,000 points each from the generated and reference sets.
We compute MMD$^2$ with a Gaussian kernel based on matrix Frobenius distance, and bidirectional NN distances under the bi-invariant metric induced by the Frobenius inner product.
Figure~\ref{fig:metric-comparison}(b) shows MMD$^2$, and Supplementary Figure~\ref{app:fig:so3-differences} compares angular marginals.

Varadhan has the lowest MMD$^2$ with both time weights; Malliavin and ISM have similar values.
Malliavin and Varadhan have similar mean NN distances in both directions.
Compared with ISM at the same exponential factor, Malliavin has a smaller generated-to-reference mean distance and a similar reference-to-generated mean distance.
For $\lambda_{\mathrm{time}}=5$, three-seed log-likelihood evaluation gives similar values for Malliavin and Varadhan on $SO(3)$ target samples, both above ISM. On held-out Earthquake data, ISM has the highest mean (Supplementary Section~\ref{app:supp:test-likelihood}). Thus the ranking depends on the metric.
Supplementary Table~\ref{app:tab:so3-nn-all} gives the NN statistics, and Section~\ref{app:supp:so3-probe-ablation} varies the Hutchinson probe count.

\subsection{Conditional SPD Generation for NYC Taxi}
\label{sec:taxi-results}
We use the public NYC Taxi data from SPD-DDPM~\citep{li2024spd} to generate $10\times10$ SPD matrices (tangent dimension 55) given 13-dimensional covariates $c$.
For each $c$, impose the required assumptions and apply the same target construction with initial distribution $p_0(\cdot\mid c)$ while holding $c$ fixed.
The network also takes $c$ as input and approximates the conditional score by $s_\theta(t,x,c)$.
We train on 7,600 examples and evaluate on 1,159 test conditions.
For each condition, we generate 20 samples using EMA parameters and a 64-step reverse GRW.
The reverse process starts from the law obtained by applying the forward GRW to training SPD matrices sampled independently of the condition.
Validation selected $\lambda_{\mathrm{time}}=0$ for Malliavin, so its exponential factor is one.
Figure~\ref{fig:metric-comparison}(c) shows the primary squared AIRM error.
Supplementary Figure~\ref{app:fig:taxi-means} compares observations and sample Fr\'echet means for Varadhan, ISM, and Malliavin at training seed 0.

\begin{table}[t]
\centering
\caption{NYC Taxi evaluation on all 1,159 test conditions for each training seed. Values are mean $\pm$ sample standard deviation across three seeds; lower is better. The biased V-statistic MMD$^2$ measures the marginal distribution pooled over conditions. Supplementary Table~\ref{app:tab:taxi-all} gives the other metrics.}
\label{tab:taxi-final}
\small
\setlength{\tabcolsep}{3pt}
\begin{tabular}{@{}lrr@{}}
\toprule
Method & Fr\'echet AIRM$^2$ & MMD$^2$ \\
\midrule
Varadhan & $3.0936\pm0.0473$ & $0.5325\pm0.0060$ \\
ISM & $4.8536\pm0.1285$ & $0.6121\pm0.0037$ \\
Malliavin & $2.9773\pm0.0346$ & $0.4993\pm0.0035$ \\
\bottomrule
\end{tabular}
\end{table}

Malliavin has the smallest mean squared AIRM error and MMD$^2$ among the three methods (Table~\ref{tab:taxi-final}).
Compared with Varadhan, it reduces the squared AIRM error of the Fr\'echet mean by about $3.8\%$ and log-Euclidean MMD$^2$ by about $6.2\%$.
Generation metrics are computed on valid SPD samples obtained by rejecting and replacing invalid samples (Supplementary Section~\ref{app:taxi:numerics}).

\paragraph{Computational cost.}
On Earthquake with batch size 512 and $\lambda_{\mathrm{time}}=0$, a 200-update NVIDIA Tesla V100 PCIe (32 GB) benchmark gives about $0.105/0.0189/0.0262$ seconds per update for Malliavin/Varadhan/ISM, including initial JIT compilation. The observed peak GPU memory is $617/607/607$ MiB. Malliavin differentiates all GRW steps and then differentiates the covariance solve within the weight divergence. Supplementary Section~\ref{app:supp:runtime} gives the timing and memory procedures.

\section{Conclusion}\label{sec:discussion}\label{sec:conclusion}
We use a Bismut-type formula from Malliavin calculus to construct score-learning targets on Riemannian manifolds without evaluating the heat kernel.
We compute these targets for a GRW using AutoDiff.
Under regularity and integrability assumptions, we prove conditional unbiasedness: the conditional expectation of the target equals the score of the GRW distribution.

Malliavin approximates the spectral score reference on Earthquake and has the lowest mean squared AIRM error and MMD$^2$ on NYC Taxi among the compared methods. Varadhan has lower MMD$^2$ on $SO(3)$, while their target-sample log-likelihoods are similar. Target computation costs more per update in the Earthquake benchmark.

Future work includes more efficient target computation, bounds on the difference between GRW and continuous-time scores, and quantitative error bounds for the generated distribution.

\section*{Acknowledgments}
The numerical computations were performed in part using the MIMS SMP computer system 
at the Center for Mathematical Modeling and Applications (CMMA), Meiji Institute for 
Advanced Study of Mathematical Sciences (MIMS), Meiji University. 
This work was supported by MEXT Promotion of Distinctive Joint Research Center Program Grant Number 
JPMXP0620335886.

\section*{AI Use Statement}
We used ChatGPT to assist with proof review, English editing, and LaTeX editing.
We used Codex to assist with implementation and code revision.
All AI-assisted outputs were reviewed by the author, who made the final decisions
and takes responsibility for the content of this paper.

\section*{Code Availability}
The implementation and accompanying experimental scripts are being prepared for public release.

\bibliography{references}

  \clearpage
  \onecolumn
  \newtheorem{supplementtheorem}{Theorem}[section]
  \newtheorem{supplementlemma}[supplementtheorem]{Lemma}
  \newtheorem{supplementproposition}[supplementtheorem]{Proposition}
  \newtheorem{supplementcorollary}[supplementtheorem]{Corollary}
  \newtheorem{supplementassumption}[supplementtheorem]{Assumption}
  \theoremstyle{definition}
  \newtheorem{supplementdefinition}[supplementtheorem]{Definition}
  \theoremstyle{remark}
  \newtheorem{supplementremark}[supplementtheorem]{Remark}
  \theoremstyle{plain}
  \let\theorem\supplementtheorem
  \let\endtheorem\endsupplementtheorem
  \let\lemma\supplementlemma
  \let\endlemma\endsupplementlemma
  \let\proposition\supplementproposition
  \let\endproposition\endsupplementproposition
  \let\corollary\supplementcorollary
  \let\endcorollary\endsupplementcorollary
  \let\assumption\supplementassumption
  \let\endassumption\endsupplementassumption
  \let\definition\supplementdefinition
  \let\enddefinition\endsupplementdefinition
  \let\remark\supplementremark
  \let\endremark\endsupplementremark

\providecommand{\M}{\mathcal M}
\providecommand{\R}{\mathbb R}
\providecommand{\E}{E}
\providecommand{\Dsp}{\mathbb D}
\providecommand{\Prob}{\mathbb P}
\providecommand{\grad}{\operatorname{grad}}
\providecommand{\diver}{\operatorname{div}}
\providecommand{\Exp}{\operatorname{Exp}}
\providecommand{\Dom}{\operatorname{Dom}}
\providecommand{\Id}{\operatorname{Id}}
\providecommand{\tr}{\operatorname{tr}}
\providecommand{\supp}{\operatorname{supp}}
\providecommand{\HS}{\operatorname{HS}}
\providecommand{\vol}{\operatorname{vol}_g}
\providecommand{\ip}[2]{\langle #1,#2\rangle}
\providecommand{\norm}[1]{\lVert #1\rVert}
\providecommand{\abs}[1]{\lvert #1\rvert}

\section*{Supplementary Material}

\noindent
This supplement gives a Malliavin--Bismut formula for the score of a manifold-valued random variable and applies it to GRWs.
We follow \citet{nualart2018} for the general formulation and notation of Malliavin calculus.
Our Wiener and Cameron--Martin spaces follow \citet[Section~1.1]{watanabe1984}.
For integration by parts relating vector-field derivatives to Malliavin derivatives, we follow \citet[Section~3]{kusuoka2003}.
For manifold-valued derivatives and covariance, we refer to \citet[Section~2]{taniguchi1983}.

Section~\ref{app:supp:setting} gives the analytic and geometric definitions.
Section~\ref{app:supp:continuous} proves the general integration-by-parts formula, score representation, and mean squared error decomposition.
Section~\ref{app:supp:grw-derivatives} identifies the GRW derivative, its adjoint, and its covariance.
Section~\ref{app:supp:finite} gives the target computation algorithm and shows that it computes the general formula.
Section~\ref{app:supp:manifold-examples} gives the manifold calculations and checks the geometric assumptions. Sections~\ref{app:supp:earth}--\ref{app:audited-settings} describe the experiments and training settings; Section~\ref{app:supp:additional-evaluations} gives additional diagnostics, score and likelihood evaluations, and computational costs.

\appendix
\numberwithin{equation}{section}

\section{Malliavin calculus and geometric integration by parts}
\label{app:supp:setting}

We define the Malliavin derivative $D$, its adjoint $D^*$, and integration by parts with respect to Riemannian volume.

\subsection{Mathematical setting}
Let $(\M,g)$ be a smooth $n$-dimensional Riemannian manifold without boundary.
For an embedded representation, denote the ambient space by $\R^N$.
Write $d\vol$ for Riemannian volume; orientability is not assumed.
We write $(Vf)(x)=df_x(V(x))=g_x(\grad f(x),V(x))$ and define $\diver_gV=\tr(\nabla V)$ using the Levi--Civita connection~\citep{lee2013smooth}.
\begin{definition}[Probability space]
Fix a time interval $[0,T]$ and a noise dimension $d$. Set
\[
 W_0=\{w\in C([0,T];\R^d):w(0)=0\}
\]
Let $(W_0,\mathcal B(W_0),\mu)$ be Wiener space, where $\mathcal B(W_0)$ is the Borel $\sigma$-algebra for the uniform topology and $\mu$ is Wiener measure.
The coordinate process $W_t(w)=w(t)$ is standard $d$-dimensional Brownian motion under $\mu$.
For the initial distribution $p_0$, define
\[
 (\Omega,\mathcal F,P)
 =\bigl(\M\times W_0,\mathcal B(\M)\otimes\mathcal B(W_0),p_0\otimes\mu\bigr)
\]
Then $X_0(x_0,w)=x_0$ and $W_t(x_0,w)=w(t)$ give independent $X_0\sim p_0$ and $W$.
We fix the initial-value coordinate and differentiate only the Wiener coordinate~\citep[Section~6, p.~1461]{sakamoto2010marked}.
Expectations are over both coordinates.
The spaces $L^p(\Omega)$ and $L^p(\Omega;K)$ below use the probability measure $P$. Random variables equal a.s.\ are identified.
\end{definition}

\begin{definition}[Cameron--Martin space]
\label{app:def:H}
Define
\begin{equation}
 H=\{h\in W_0:h\text{ is absolutely continuous},\ \dot h\in L^2([0,T];\R^d)\},
 \qquad
 \ip{h}{k}_H=\int_0^T\ip{\dot h_s}{\dot k_s}_{\R^d}\,ds
 \label{app:eq:H}
\end{equation}
For $h\in H$, write $W(h)=\int_0^T\dot h_s\cdot dW_s$.
This defines a centered Gaussian family with $\E[W(h)W(k)]=\ip{h}{k}_H$.
\end{definition}

\subsection{The Malliavin derivative and its adjoint}
\begin{definition}[$\mathcal S$ and the Malliavin derivative]
\label{app:def:malliavin}
Let $C^\infty_{\nearrow}(\R^r)$ be the space of smooth functions whose values and all partial derivatives have at most polynomial growth.
Define the class of smooth cylindrical random variables on Wiener space by
\[
 \mathcal S=\{f(W(h_1),\ldots,W(h_r)):r\ge1,\ f\in C^\infty_{\nearrow}(\R^r),\ h_1,\ldots,h_r\in H\}
\]
For $F=f(W(h_1),\ldots,W(h_r))\in\mathcal S$, its Malliavin derivative is
\begin{equation}
 DF=\sum_{j=1}^r(\partial_jf)(W(h_1),\ldots,W(h_r))h_j\in L^2(\Omega;H)
 \label{app:eq:polynomial-derivative-supp}
\end{equation}
If $f$ is a polynomial, then $F$ is a Wiener polynomial.
\end{definition}

\begin{definition}[Malliavin Sobolev spaces]
\label{app:def:malliavin-sobolev}
On the product probability space $\Omega=\M\times W_0$, the derivative acts only on the Wiener coordinate.
For bounded measurable $a:\M\to\mathbb R$ and $F\in\mathcal S$, set $D(a(X_0)F)=a(X_0)DF$ and extend linearly to finite sums.
Denote the closure of this operator from $L^2(\Omega)$ to $L^2(\Omega;H)$ by $D$.
Its domain is $\Dsp^{1,2}=\Dom(D)$, equipped with the norm
\[
 \norm{F}_{1,2}^2=\E[|F|^2]+\E[\norm{DF}_H^2]
\]
For a separable Hilbert space $K$, define $\Dsp^{1,2}(K)$ through the corresponding $L^2(\M,p_0;K)$-valued derivative, with norm
\[
 \norm{F}_{1,2;K}^2
 =\E\bigl[\norm{F}_K^2+\norm{DF}_{H\otimes K}^2\bigr]
\]
\end{definition}
This product-space construction corresponds to the partial Malliavin calculus of \citet{nualart1989partial}.

\begin{remark}[Derivative convention]
The isometry $I:H\to L^2([0,T];\mathbb R^d)$, $I(h)=\dot h$, identifies our $H$-valued derivative with the $L^2([0,T];\mathbb R^d)$-valued derivative.
If $\mathcal{D}F$ denotes the derivative in the notation of Nualart and Nualart, then $\mathcal{D}F=I(DF)$, or equivalently $(DF)(s)=\int_0^s\mathcal{D}_rF\,dr$.
\end{remark}

\begin{definition}[Adjoint of the Malliavin derivative (Skorokhod integral)]
\label{app:def:skorokhod}
For $u\in L^2(\Omega;H)$, we write $u\in\Dom(D^*)$ if there exists $H_u\in L^2(\Omega)$ such that
\begin{equation}
 \E[F H_u]=\E[\ip{DF}{u}_H]
 \label{app:eq:duality}
\end{equation}
for every $F\in\Dsp^{1,2}$. We then set $D^*u=H_u$, which is unique.
This operator is the adjoint of $D$, also called the Skorokhod integral.
It corresponds to $\delta$ in \citet[Chapter~3]{nualart2018}.
\end{definition}

In our notation, the inclusion and estimate in \citet[Section~3.3, p.~55]{nualart2018} are
\begin{equation}
 \Dsp^{1,2}(H)\subset\Dom(D^*),\qquad
 \norm{D^*u}_{L^2(\Omega)}^2\le\norm{u}_{1,2;H}^2,
 \quad u\in\Dsp^{1,2}(H)
 \label{app:eq:skorokhod-bound}
\end{equation}

\begin{lemma}[Product formula for the Skorokhod integral]
\label{app:lem:skorokhod-product}
For $F_1,\ldots,F_r\in\mathcal S$ and $h_1,\ldots,h_r\in H$, the variable $u=\sum_{j=1}^rF_jh_j$ belongs to $\Dom(D^*)$ and
\begin{equation}
 D^*u=\sum_{j=1}^r\{F_jW(h_j)-\ip{DF_j}{h_j}_H\}
 \label{app:eq:adjoint-product-supp}
\end{equation}
\end{lemma}
See \citet[Definition~3.2.2 and Proposition~3.2.4]{nualart2018} for the proof.
Lemma~\ref{app:lem:gaussian-div} extends this formula to the finite-dimensional weights.

Set $\mathcal F_s^0=\sigma(X_0,W_r:0\le r\le s)$.
If $\dot u$ is predictable with respect to $(\mathcal F_s^0)_{0\le s\le T}$ and $\E\int_0^T\norm{\dot u_s}_{\R^d}^2\,ds<\infty$, then $u\in\Dom(D^*)$ and $D^*u=\int_0^T\dot u_s\cdot dW_s$~\citep[Theorem~3.4.2]{nualart2018}.

\subsection{Manifold-valued derivatives and the forward process}\label{app:supp:manifold-forward}
Following \citet[Section~2]{taniguchi1983}, we treat manifold-valued Wiener functionals by composition with smooth test functions.
We use the following first-order conditions, rather than the all-order regularity in that work.
\begin{definition}[Malliavin derivative and covariance of a manifold-valued random variable]
\label{app:def:manifold-derivative}
Let $X$ be an $\M$-valued random variable.
We write $X\in\mathbb D^{1,2}(\M)$ if $\varphi(X)\in\Dsp^{1,2}$ for every $\varphi\in C_c^\infty(\M)$.
A measurable random bounded linear map $DX:H\to T_X\M$ is called the Malliavin derivative of $X$ if
\begin{equation}
 \ip{D(\varphi(X))}{h}_H=d\varphi_X(DX(h)),\qquad h\in H
 \label{app:eq:chain}
\end{equation}
holds a.s.
Take the adjoint $(DX)^*$ with respect to the inner product on $H$ and $g_X$, and define the Malliavin covariance by $\gamma_X=DX\circ(DX)^*$.
Boundedness is samplewise. Since the range is finite-dimensional, $DX$ is an HS operator a.s.
The condition $\E[\norm{DX}_{\HS}^2]<\infty$ is imposed separately and is not part of this definition.
\end{definition}

The covariance $\gamma_X$ is a nonnegative self-adjoint operator on $T_X\M$.
For $\varphi,\psi\in C_c^\infty(\M)$,
\[
 g_X\bigl(\gamma_X\grad\varphi(X),\grad\psi(X)\bigr)
 =\ip{D(\varphi(X))}{D(\psi(X))}_H
 .
\]
This is the cotangent-space covariance in \citet[eq.~(2.12)]{taniguchi1983}, represented on the tangent space through the metric.
The symbol $\top$ below denotes the transpose of a Euclidean matrix.

\paragraph{The Brownian forward process and its realization on Wiener space.}
Our forward process is Riemannian Brownian motion with constant coefficient $\sigma>0$:
\begin{equation}
 dX_s=\sigma\,dB_s^{\M},\qquad
 L=\frac{\sigma^2}{2}\Delta_\M,\qquad X_0\sim p_0.
 \label{app:eq:forward-sde-supp}
\end{equation}
We assume non-explosion on the time interval considered and use a realization driven by Euclidean Brownian motion $W$.
For stochastic development on the orthonormal frame bundle, choose an initial frame above $X_0$ measurably.
Projecting the solution of the horizontal Stratonovich SDE with coefficient $\sigma$ onto $\M$ gives a realization with $d=n$~\citep[Section~3.1]{hsu2002}.
Keep this initial frame fixed when differentiating the Wiener coordinate.
Realizations with redundant noise directions are also allowed; Section~\ref{app:supp:continuous} specifies the required Malliavin regularity.
We do not assume a global orthonormal frame on $\M$.

If the transition density exists, then $p_s(x)=\int_\M p_{s|0}(x|x_0)\,p_0(dx_0)$.
Suppose differentiation can be interchanged with the integral, the transition density is positive on the support considered, and $\E[|\grad_x\log p_{s|0}(X_s|X_0)|_g]<\infty$.
Then $\E[\grad_x\log p_{s|0}(X_s|X_0)\mid X_s]=\grad\log p_s(X_s)$.

\section{Malliavin--Bismut representations and score learning}
\label{app:supp:continuous}

For a general $\M$-valued random variable $X$, we prove an integration-by-parts formula, a score representation when a density exists, and a mean squared error decomposition under $\E[|S|_g^2]<\infty$.

\subsection{Covering, scalar integration by parts, and the score}

\citet[Section~3]{kusuoka2003} expresses vector-field derivatives through Malliavin derivatives and uses the adjoint $D^*$ to construct integration-by-parts weights.
We follow this construction, using duality on Wiener space and integration by parts with respect to Riemannian volume.
Let $V$ be a smooth vector field on $\M$.

\begin{assumption}[Invertibility of the Malliavin covariance]
\label{app:ass:covariance}
$X$ has a Malliavin derivative in the sense of Definition~\ref{app:def:manifold-derivative}, and $\gamma_X:T_X\M\to T_X\M$ is invertible a.s.
\end{assumption}

\begin{definition}
\label{app:def:covering}
If $X$ satisfies Assumption~\ref{app:ass:covariance}, then
\begin{equation}
 u^V=(DX)^*\bigl(\gamma_X^{-1}(V(X))\bigr)
 \label{app:eq:continuous-cover}
\end{equation}
satisfies $DX(u^V)=V(X)$.
We call $u^V$ a covering vector field of $X$ corresponding to $V$~\citep[Definition~7.4.1]{nualart2018}.
For every $\varphi\in C_c^\infty(\M)$, the chain rule gives
\[
 (V\varphi)(X)=\ip{D(\varphi(X))}{u^V}_H
\]
\end{definition}
\begin{theorem}[Malliavin--Bismut integration by parts and score representation]
\label{app:thm:continuous}
Suppose $X$ satisfies Assumption~\ref{app:ass:covariance}, $u^V\in\Dom(D^*)$, and $\diver_gV(X)\in L^1(\Omega)$.
Set $S^V=-D^*u^V-\diver_gV(X)$. Then $S^V\in L^1(\Omega)$, and for every $\varphi\in C_c^\infty(\M)$,
\begin{equation}
 \E[\varphi(X)S^V]=-\E[\diver_g(\varphi V)(X)].
 \label{app:eq:exact-tested}
\end{equation}
If, in addition, $X$ has a positive $C^1$ density $p$ with respect to $d\vol$, then
\begin{equation}
 \E[S^V\mid X]=V\log p(X)\quad\text{a.s.}
 \label{app:eq:continuous-score}
\end{equation}
Equivalently, $V\log p(x)=-\E[D^*u^V\mid X=x]-\diver_gV(x)$ for $p\,d\vol$-a.e.\ $x$.
If $\diver_gV(X)\in L^2(\Omega)$, then $S^V\in L^2(\Omega)$; under the density assumption, $(V\log p)(X)\in L^2(\Omega)$ as well.
\end{theorem}
\begin{proof}
Since $D^*u^V\in L^2(\Omega)\subset L^1(\Omega)$ and $\diver_gV(X)\in L^1(\Omega)$, we have $S^V=-D^*u^V-\diver_gV(X)\in L^1(\Omega)$.
For $\varphi\in C_c^\infty(\M)$, duality and the covering identity give
\begin{equation}
 \E[\varphi(X)D^*u^V]
 =\E[\ip{D(\varphi(X))}{u^V}_H]
 =\E[(V\varphi)(X)]
 \label{app:eq:continuous-tested}
\end{equation}
The product rule $\diver_g(\varphi V)=V\varphi+\varphi\diver_gV$ yields \eqref{app:eq:exact-tested}.

Since $\M$ has no boundary and $\varphi pV$ has compact support, the divergence theorem gives $\int_\M\diver_g(\varphi pV)(x)\,d\vol(x)=0$. Hence
\begin{equation}
 \begin{aligned}
 \E[(V\varphi)(X)]
 &=\int_\M(V\varphi)(x)p(x)\,d\vol(x)\\
 &=-\int_\M\varphi(x)\{(Vp)(x)+p(x)\diver_gV(x)\}\,d\vol(x)\\
 &=-\E[\varphi(X)\{(V\log p)(X)+\diver_gV(X)\}].
 \end{aligned}
 \label{app:eq:geometric-ibp}
\end{equation}
Together with \eqref{app:eq:continuous-tested}, this implies, for every $\varphi\in C_c^\infty(\M)$,
\[
 \int_\M\varphi(x)
 \bigl\{p(x)\E[D^*u^V\mid X=x]+(Vp)(x)+p(x)\diver_gV(x)\bigr\}\,d\vol(x)=0
\]
The expression in braces belongs to $L^1_{\mathrm{loc}}(\M,d\vol)$, so it vanishes for $d\vol$-a.e.\ $x$.
Since $p(x)>0$, we obtain $\E[S^V\mid X=x]=(V\log p)(x)$ for $p\,d\vol$-a.e.\ $x$.
This proves \eqref{app:eq:continuous-score}.

If $\diver_gV(X)\in L^2(\Omega)$, then
\[
 \E[|S^V|^2]\le 2\E[|D^*u^V|^2]+2\E[|\diver_gV(X)|^2]<\infty
\]
Under the density assumption, conditional Jensen's inequality gives
\[
 \E[|(V\log p)(X)|^2]
 =\E\!\left[\left|\E[S^V\mid X]\right|^2\right]
 \le\E[|S^V|^2]<\infty
\]
\end{proof}

\subsection{Tangent-vector reconstruction and mean squared error decomposition}
\label{app:supp:regression}
Suppose finitely many smooth vector fields $V_1,\ldots,V_L$ satisfy
\begin{equation}
 \sum_{\ell=1}^Lg_x(v,V_\ell(x))V_\ell(x)=v,\qquad v\in T_x\M
 \label{app:eq:continuous-parseval}
\end{equation}
Then $\grad f=\sum_\ell(V_\ell f)V_\ell$.

\begin{corollary}[Tangent-vector-valued targets and the score]
\label{app:cor:continuous-vector}
Suppose $X$ satisfies Assumption~\ref{app:ass:covariance}.
For each $V_\ell$ in \eqref{app:eq:continuous-parseval}, assume $u^{V_\ell}\in\Dom(D^*)$ and $\diver_gV_\ell(X)\in L^1(\Omega)$.
Set $S=\sum_{\ell=1}^LS^{V_\ell}V_\ell(X)\in T_X\M$. Then $\E[|S|_g]<\infty$.
If $X$ has a positive $C^1$ density $p$, then
\begin{equation}
 \E[S\mid X]=s(X),\qquad s=\grad\log p
 \label{app:eq:vector-score}
\end{equation}
If $S^{V_\ell}\in L^2(\Omega)$ for $\ell=1,\ldots,L$, then $\E[|S|_g^2]<\infty$.
\end{corollary}
\begin{proof}
The reconstruction formula \eqref{app:eq:continuous-parseval} gives $\sum_\ell g_x(v,V_\ell(x))^2=|v|_g^2$.
Taking $v=V_\ell(x)$ gives $|V_\ell(x)|_g^4\le |V_\ell(x)|_g^2$, hence $|V_\ell(x)|_g\le1$.
For any $c\in\R^L$, Cauchy--Schwarz gives
\[
 \left|\sum_{\ell=1}^Lc_\ell V_\ell(x)\right|_g
 =\sup_{|v|_g=1}\left|\sum_{\ell=1}^Lc_\ell g_x(v,V_\ell(x))\right|
 \le\left(\sum_{\ell=1}^L|c_\ell|^2\right)^{1/2}
\]
By Theorem~\ref{app:thm:continuous}, $S^{V_\ell}\in L^1(\Omega)$, so
\[
 \E[|S|_g]\le\sum_{\ell=1}^L\E[|S^{V_\ell}|]<\infty.
\]
Under the density assumption, \eqref{app:eq:continuous-score} and reconstruction give
\[
 \begin{aligned}
 \E[S\mid X]
 &=\sum_{\ell=1}^L\E[S^{V_\ell}\mid X]V_\ell(X)\\
 &=\sum_{\ell=1}^L(V_\ell\log p)(X)V_\ell(X)
 =\grad\log p(X).
 \end{aligned}
\]
Finally, if $S^{V_\ell}\in L^2(\Omega)$ for $\ell=1,\ldots,L$, the preceding bound yields
\[
 \E[|S|_g^2]\le\sum_{\ell=1}^L\E[|S^{V_\ell}|^2]<\infty
\]
\end{proof}

\begin{proposition}[Mean squared error decomposition]
\label{app:prop:regression}
Under the assumptions of Corollary~\ref{app:cor:continuous-vector}, suppose $X$ has a positive $C^1$ density $p$ and $S^{V_\ell}\in L^2(\Omega)$ for $\ell=1,\ldots,L$.
For every measurable tangent vector field $v$ with $\E[|v(X)|_g^2]<\infty$,
\begin{equation}
 \E[|v(X)-S|_g^2]
 =\E[|v(X)-s(X)|_g^2]+\E[|S-s(X)|_g^2]
 \label{app:eq:regression}
\end{equation}
\end{proposition}
\begin{proof}
Corollary~\ref{app:cor:continuous-vector} and conditional Jensen's inequality give $\E[|s(X)|_g^2]\le\E[|S|_g^2]<\infty$.
Set $A=v(X)-s(X)$ and $B=S-s(X)$.
Then $\E[|A|_g^2]<\infty$ and $\E[|B|_g^2]<\infty$, and Cauchy--Schwarz gives
\[
 \E[|g_X(A,B)|]\le\bigl(\E[|A|_g^2]\bigr)^{1/2}
 \bigl(\E[|B|_g^2]\bigr)^{1/2}<\infty
\]

Take a compact set $K$ in the domain $O$ of a local frame $E_1,\ldots,E_n$.
With $G(x)=(g_x(E_i,E_j))_{i,j}$, we have $g_x(a,b)=[a]^\top G(x)[b]$.
Both $G$ and $G^{-1}$ are bounded on $K$, so the Riemannian norm and the Euclidean coordinate norm are equivalent there.
Set $I_K=\mathbf1_{\{X\in K\}}$.
Coordinate expressions and matrix products containing $I_K$ below are defined to be zero outside this event.
Then $I_K[A],I_K[B]\in L^2(\Omega;\R^n)$, and Corollary~\ref{app:cor:continuous-vector} gives $\E[I_K[B]\mid X]=0$.
Taking the coefficients that depend on $X$ outside the conditional expectation yields
\[
 \E[I_Kg_X(A,B)\mid X]
 =(I_K[A])^\top G(X)\E[I_K[B]\mid X]=0.
\]
A countable cover of $\M$ by such sets $K$ gives $\E[g_X(A,B)\mid X]=0$ a.s.
Take expectations and expand the square of $v(X)-S=A-B$ to obtain \eqref{app:eq:regression}.
\end{proof}
For training, we parameterize $v$ by a tangent-vector-valued neural network $s_\theta$ and minimize $\E[|s_\theta(X)-S|_g^2]$ over $\theta$.
The second term on the right of \eqref{app:eq:regression} does not depend on $\theta$.
Thus, this optimization is equivalent to minimizing the mean squared error $\E[|s_\theta(X)-s(X)|_g^2]$ to the true score.

\subsection{Vector fields for gradient reconstruction}
\begin{proposition}[Vector fields satisfying the reconstruction formula]
\label{app:prop:reconstruction-fields}
\begin{enumerate}
\item For an orthonormal frame $E_1,\ldots,E_n$ on an open set $O\subset\M$ and $x\in O$,
\[
 \grad f(x)=\sum_{\ell=1}^n(E_\ell f)(x)E_\ell(x)
\]
\item Suppose an isometric embedding $\iota:\M\to\R^N$ is given.
Identify $T_x\M$ with its image, let $P_x$ be the orthogonal projection onto it, and let $E_1,\ldots,E_N$ be the standard basis of $\R^N$.
Then $V_\ell(x)=P_x(E_\ell)$ ($\ell=1,\ldots,N$, $L=N$) satisfies \eqref{app:eq:continuous-parseval}.
\item Under our manifold assumptions, a finite family of global smooth vector fields satisfying \eqref{app:eq:continuous-parseval} exists without a prescribed isometric embedding.
\end{enumerate}
\end{proposition}

\begin{proof}
The first claim is expansion in an orthonormal basis of $T_x\M$.
For the second, if $v\in T_x\M$, then
\[
 \sum_{\ell=1}^Ng_x(v,P_x(E_\ell))P_x(E_\ell)
 =P_x\left(\sum_{\ell=1}^N\ip{v}{E_\ell}_{\R^N}E_\ell\right)=P_x(v)=v
\]

For the third, choose a smooth Whitney embedding $\iota:\M\to\R^N$ and set $L=N$~\citep{lee2013smooth}.
Write $J_x=d\iota_x$, with adjoint taken relative to $g_x$ and the Euclidean inner product.
Since $J_x$ is injective, $A_x=J_x^*\circ J_x$ is positive definite. Set
\[
 V_\ell(x)=A_x^{-1/2}(J_x^*(E_\ell))
\]
The inverse square root is smooth on positive definite operators, so each $V_\ell$ is smooth, and
\[
 \sum_{\ell=1}^Ng_x(v,V_\ell(x))V_\ell(x)
 =(A_x^{-1/2}\circ J_x^*\circ J_x\circ A_x^{-1/2})(v)=v
\]
\end{proof}

A family satisfying \eqref{app:eq:continuous-parseval} is called a moving Parseval frame~\citep{freeman2012moving}.
The first claim is local on $O$; the second and third give global constructions.

\paragraph{Application to the forward process and the GRW.}
For fixed $t\in(0,T]$, under the assumptions of Theorem~\ref{app:thm:continuous} and Corollary~\ref{app:cor:continuous-vector} with $X=X_t$ and $p=p_t$, denote the weights and targets by $u_t^V$, $S_t^V$, and $S_t$.
Section~\ref{app:supp:finite} gives the conditions and computations for $X=X_t^\Delta$ and $p=p_t^\Delta$.

\section{Malliavin derivatives and covariance of the GRW}
\label{app:supp:grw-derivatives}

\subsection{Matrix representations and adjoints}
\label{app:supp:matrix-conventions}
Fix $x\in\M$ and a positive integer $q$. Let $\{e_i\}_{i=1}^q$ be the standard basis of $\R^q$ and $\{E_i\}_{i=1}^n$ an orthonormal basis of $T_x\M$.
For a linear map $L:\R^q\to T_x\M$ and a tangent vector $v$, write
\[
 L(e_j)=\sum_{i=1}^n[L]_j^iE_i,\qquad
 v=\sum_{i=1}^n[v]^iE_i
\]
where $[L]_j^i=g_x(L(e_j),E_i)$ and $[v]^i=g_x(v,E_i)$.
Thus, $[L]_j^i$ is the entry in row $i$ and column $j$ of $[L]\in\R^{n\times q}$. We write its $j$th column as $[L]_j^{\cdot}=([L]_j^1,\ldots,[L]_j^n)^\top$. Matrix products and transposes use this row and column convention. We use the same convention for operators on $T_x\M$, and parentheses for operator arguments. The basis can be chosen locally near each $x$; it is distinct from the global fields $V_\ell$ used in the score representation in Section~\ref{app:supp:continuous}.
The Hilbert--Schmidt (HS) norm of $L$ is
\[
 \norm{L}_{\HS}^2
 =\sum_{i=1}^q g_x(L(e_i),L(e_i))
 =\sum_{i=1}^q\sum_{j=1}^n\bigl([L]_i^j\bigr)^2
 =\norm{[L]}_{\HS}^2
\]
Thus, it is the square root of the sum of the squared matrix entries.
The adjoint $L^*:T_x\M\to\R^q$ is defined by
$g_x(L(u),v)=\ip{u}{L^*(v)}_{\R^q}$.
In orthonormal bases,
$[L^*]_i^j=\ip{e_j}{L^*(E_i)}_{\R^q}
=g_x(L(e_j),E_i)=[L]_j^i$,
so $[L^*]=[L]^\top$.

\subsection{Gaussian representation and Malliavin derivative of the GRW}
\label{app:supp:autodiff-justification}
Let $V_1,\ldots,V_L$ satisfy \eqref{app:eq:continuous-parseval}, set $d=L$, and define $u(x)z=\sum_{\ell=1}^Lz_\ell V_\ell(x)$.
The reconstruction identity gives $u(x)u(x)^*=\Id_{T_x\M}$, so $u(x)$ maps a standard Gaussian vector in $\R^d$ to an isotropic Gaussian tangent vector.
We use these same fields for the GRW noise and score reconstruction. The noise map $u(x):\R^d\to T_x\M$ is distinct from the covering weight $u_t^V\in H$.
For the GRW construction, see \citet[Section~3.3, Algorithm~1]{debortoli2022riemannian}.

As in the main text, fix $\Delta=T/m$. For $t\in(0,T]$, set $m_t=\lceil t/\Delta\rceil$, $r_k=\min(k\Delta,t)$ for $k=0,\ldots,m_t$, and $\Delta_k=r_k-r_{k-1}$ for $k=1,\ldots,m_t$. The independent increments $Z_k=(W_{r_k}-W_{r_{k-1}})/\sqrt{\Delta_k}\in\R^d$ form the input $Z=(Z_1,\ldots,Z_{m_t})\sim N(0,I_q)$, where $q=d\,m_t$.

\paragraph{Derivatives with respect to the Gaussian input.}
Consider the GRW map $F_t^\Delta:\M\times\R^q\to\M$. Fix $x_0\in\M$ and a point where the map is differentiable in $z$. For $u\in\R^q$, the curve
\[
 \varepsilon\longmapsto F_t^\Delta(x_0,z+\varepsilon u)\in\M
\]
in $\M$ defines the derivative
\begin{equation}
 \begin{aligned}
 D_zF_t^\Delta(x_0,z)(u)
 &:=\left.\frac{d}{d\varepsilon}F_t^\Delta(x_0,z+\varepsilon u)\right|_{\varepsilon=0}
 \in T_{F_t^\Delta(x_0,z)}\M,\\
 D_zF_t^\Delta(x_0,z)&:\R^q\longrightarrow T_{F_t^\Delta(x_0,z)}\M
 \end{aligned}
 \label{app:eq:gaussian-derivative}
\end{equation}
at $\varepsilon=0$. We use the same definition for vector- and matrix-valued functions. For such a function, or for $f=F_t^\Delta(x_0,\cdot)$, the standard basis $e_j$ of $\R^q$ gives
\begin{equation}
 \partial_jf(z):=D_zf(z)(e_j),\qquad
 D_zf(z)(u)=\sum_{j=1}^qu_j\partial_jf(z)
 \label{app:eq:partial-total-derivative}
\end{equation}
After differentiation, evaluate at $(x_0,z)=(X_0,Z)$ and set
\begin{equation}
 X_t^\Delta=F_t^\Delta(X_0,Z),\qquad
 D_zX_t^\Delta:=D_zF_t^\Delta(X_0,Z):\R^q\to T_{X_t^\Delta}\M
 \label{app:eq:finite-endpoint}
\end{equation}
We assume geodesic completeness so that the exponential map is defined on the whole tangent space. This condition is separate from nonexplosion of Brownian motion \citep{debortoli2022riemannian,hsu2002}.
Define
\begin{equation}
  \gamma_t^\Delta(x_0,z)
:=D_zF_t^\Delta(x_0,z)\circ D_zF_t^\Delta(x_0,z)^*
:T_{F_t^\Delta(x_0,z)}\M\to T_{F_t^\Delta(x_0,z)}\M
\end{equation}
and, at the random input, write
\begin{equation}
 \gamma_t^\Delta:=\gamma_t^\Delta(X_0,Z)
 =D_zX_t^\Delta\circ(D_zX_t^\Delta)^*
\end{equation}

\begin{assumption}[Differentiability and integrability of the GRW map]
\label{app:ass:grw-derivative}
Fix $t,\Delta$. For $p_0$-a.e.\ $x_0$, the map $F_t^\Delta(x_0,\cdot)$ is $C^1$, and $\E[\norm{D_zX_t^\Delta}_{\HS}^2]<\infty$.
\end{assumption}

Using the standard basis $e_i$ of $\R^d$, define $h_{k,i}\in H$ by
\[
 \dot{h}_{k,i}=\Delta_k^{-1/2}\mathbf1_{[r_{k-1},r_k)}e_i,
 \qquad k=1,\ldots,m_t,\quad i=1,\ldots,d
\]
and enumerate these elements as $h_j$ with $j=(k-1)d+i$. They form an orthonormal system. Here $Z_k$ is the $d$-dimensional input at step $k$, and the $j$th component of the full input $Z\in\R^q$ satisfies $\langle Z,e_j\rangle_{\R^q}=(Z_k)_i=W(h_j)$.

\begin{proposition}[Malliavin derivative, adjoint, and covariance of the GRW]
\label{app:prop:AD}
Under Assumption~\ref{app:ass:grw-derivative}, $X_t^\Delta\in\Dsp^{1,2}(\M)$ and
\begin{equation}
 DX_t^\Delta(h)=\sum_{j=1}^q\partial_jF_t^\Delta(X_0,Z)\ip{h_j}{h}_H,
 \qquad h\in H
 \label{app:eq:AD-exact}
\end{equation}
For $v\in T_{X_t^\Delta}\M$, its adjoint is
\begin{equation}
 (DX_t^\Delta)^*(v)=\sum_{j=1}^qg_{X_t^\Delta}(D_zX_t^\Delta(e_j),v)h_j
 \label{app:eq:AD-adjoint}
\end{equation}
Moreover, a.s.,
\[
 \begin{aligned}
 \norm{DX_t^\Delta}_{\HS}^2
 &=\sum_{j=1}^q|\partial_jF_t^\Delta(X_0,Z)|_g^2
 =\norm{D_zX_t^\Delta}_{\HS}^2,\\
 DX_t^\Delta\circ(DX_t^\Delta)^*
 &=D_zX_t^\Delta\circ(D_zX_t^\Delta)^*
 =\gamma_t^\Delta
 \end{aligned}
\]
Hence $\E[\norm{DX_t^\Delta}_{\HS}^2]<\infty$, and $\gamma_t^\Delta$ is the Malliavin covariance of $X_t^\Delta$.
\end{proposition}
\begin{proof}
The right-hand side of \eqref{app:eq:AD-exact} defines an a.s.\ bounded linear map $L:H\to T_{X_t^\Delta}\M$. Complete $h_1,\ldots,h_q$ to an orthonormal basis of $H$. This gives the stated HS norm and covariance identities with $L$ in place of $DX_t^\Delta$. Assumption~\ref{app:ass:grw-derivative} gives $\E[\norm{L}_{\HS}^2]<\infty$. Taking the inner product of the right-hand side of \eqref{app:eq:AD-exact} with $v$ gives the adjoint formula.

For $\varphi\in C_c^\infty(\M)$, set
\[
 G_\varphi:=\sum_{j=1}^q
 d\varphi_{X_t^\Delta}(\partial_jF_t^\Delta(X_0,Z))h_j
\]
Since $\norm{G_\varphi}_H^2\le\norm{d\varphi}_\infty^2\norm{L}_{\HS}^2$ and $\varphi$ is bounded, the usual chain rule, truncation and smoothing in the Gaussian variables, and closedness of $D$ give $\varphi(X_t^\Delta)\in\Dsp^{1,2}$ and $D(\varphi(X_t^\Delta))=G_\varphi$ \citep[Sections 3.2--3.3]{nualart2018}.
Thus $\ip{D(\varphi(X_t^\Delta))}{h}_H=d\varphi_{X_t^\Delta}(L(h))$, and Definition~\ref{app:def:manifold-derivative} gives $DX_t^\Delta=L$.
\end{proof}
AutoDiff computes the coefficients in \eqref{app:eq:AD-exact}, so differentiation introduces no additional discretization error.

\section{Algorithm for computing GRW targets}
\label{app:supp:finite}
\subsection{General algorithm}
\label{app:supp:matrix-implementation}
Use the notation of Section~\ref{app:supp:grw-derivatives} and set $x=X_t^\Delta$. We first give the computation common to all manifolds. Section~\ref{app:supp:covering-justification} identifies its output with the target in Section~\ref{app:supp:continuous}. Section~\ref{app:supp:manifold-examples} specifies the required quantities for each manifold.

Let the smooth vector fields $V_1,\ldots,V_L$ satisfy the reconstruction identity \eqref{app:eq:continuous-parseval}. Impose the invertibility condition in Assumption~\ref{app:ass:covariance} on $\gamma_t^\Delta=D_zX_t^\Delta\circ(D_zX_t^\Delta)^*$.
\paragraph{Step 1: GRW and its derivative}
Fix the initial value and time partition, and compute $x=X_t^\Delta$. Use AutoDiff to compute the tangent vectors $\partial_jF_t^\Delta(X_0,Z)=D_zX_t^\Delta(e_j)$. When $x$ is matrix-valued, each partial derivative is also treated as a tangent vector.

\paragraph{Step 2: Matrix representation of the Malliavin covariance}
\begin{equation}
 \begin{aligned}
 [D_zX_t^\Delta]_j^i&=g_x(\partial_jF_t^\Delta(X_0,Z),E_i),\\
 {}[\gamma_t^\Delta]&=[D_zX_t^\Delta][D_zX_t^\Delta]^\top\in\R^{n\times n}.
 \end{aligned}
 \label{app:eq:implementation-coordinates}
\end{equation}
Section~\ref{app:supp:manifold-examples} gives the coordinate formulas for each manifold.

\paragraph{Step 3: Covering weight}
For each $\ell=1,\ldots,L$, solve $[\gamma_t^\Delta]c_\ell=[V_\ell(x)]$ and set $U_t^{\Delta,V_\ell}=[D_zX_t^\Delta]^\top c_\ell$.
Collect the columns as $C=(c_1,\ldots,c_L)\in\R^{n\times L}$, $V(x)=([V_1(x)],\ldots,[V_L(x)])\in\R^{n\times L}$, and $U=(U_t^{\Delta,V_1},\ldots,U_t^{\Delta,V_L})\in\R^{q\times L}$. Then
\begin{equation}
 [\gamma_t^\Delta]C=V(x),\qquad
 U=[D_zX_t^\Delta]^\top C
 \label{app:eq:implementation-solve}
\end{equation}
Here $V(x)$ is a matrix of coordinate columns, distinct from the individual vector fields $V_\ell$. Solve the linear system for all columns without forming the inverse.
Each $U_t^{\Delta,V_\ell}\in\R^q$ is a covering weight for the Gaussian input.
Section~\ref{app:supp:manifold-examples} specifies the right-hand side for each manifold.

\paragraph{Step 4: Divergence with respect to the Gaussian input and target reconstruction}
View Steps 1--3 as a map $U:\R^q\to\R^{q\times L}$ and compute
\begin{equation}
 \rho_\ell=\sum_{j=1}^q(\partial_jU(Z))_{j\ell}
 \label{app:eq:implementation-jvp}
\end{equation}
By \eqref{app:eq:partial-total-derivative}, $\partial_jU(Z)=D_zU(Z)(e_j)$. Use AutoDiff to compute $D_zU(Z)(e_j)$ and sum the $j$th rows of the resulting matrices. This gives the divergence of every column. Differentiate through the dependence on $X_t^\Delta$, the tangent frame, the vector fields, and the linear solve. Finally, compute
\begin{equation}
 \begin{aligned}
 S_\ell&=-(U^\top Z)_\ell+\rho_\ell-\diver_gV_\ell(x),\\
 S_t^\Delta&=\sum_{\ell=1}^LS_\ell V_\ell(x)
 \end{aligned}
 \label{app:eq:implementation-teacher}
\end{equation}
where $S_\ell=S_t^{\Delta,V_\ell}$.

\subsection{Identification with the general formulas}
\label{app:supp:covering-justification}
\label{app:supp:finite-unbiasedness}
\begin{assumption}[Regularity of the computed weight]
\label{app:ass:finite}
Under Assumption~\ref{app:ass:grw-derivative}, fix $V\in\Gamma^\infty(TM)$,
the space of smooth vector fields on $M$. Assume that $F_t^\Delta(x_0,\cdot)$ is $C^2$ for $p_0$-a.e.\ $x_0$ and that $\gamma_t^\Delta$ is invertible a.s. For the weight $U_t^{\Delta,V}$ in \eqref{app:eq:implementation-solve}, assume
\begin{equation}
 U_t^{\Delta,V}\in\Dsp^{1,2}(\R^q),\qquad
 \diver_gV(X_t^\Delta)\in L^2(\Omega)
 \label{app:eq:weight-regularity}
\end{equation}
\end{assumption}
Regularity and positivity of the density are assumed separately in Theorem~\ref{app:thm:finite}. These regularity and integrability conditions require verification for each implementation.

\paragraph{Steps 1--2: Derivative and covariance.}
By Proposition~\ref{app:prop:AD} and the matrix representation of the adjoint in Section~\ref{app:supp:matrix-conventions}, the matrices in \eqref{app:eq:implementation-coordinates} represent $D_zX_t^\Delta$ and its Malliavin covariance $\gamma_t^\Delta$.

\paragraph{Step 3: Identification of the covering.}
\label{app:step:covering}
Equation~\eqref{app:eq:implementation-solve} and the matrix representation of the adjoint give $U_t^{\Delta,V}=(D_zX_t^\Delta)^*((\gamma_t^\Delta)^{-1}(V(x)))$.
Hence \eqref{app:eq:AD-adjoint} implies
\begin{equation}
 u_t^{\Delta,V}:=\sum_{j=1}^q(U_t^{\Delta,V})_jh_j
 =(DX_t^\Delta)^*\bigl((\gamma_t^\Delta)^{-1}(V(X_t^\Delta))\bigr)
 \label{app:eq:finite-cover-identification}
\end{equation}
This is exactly the covering in \eqref{app:eq:continuous-cover} with $X=X_t^\Delta$. In particular, $D_zX_t^\Delta(U_t^{\Delta,V})=V(x)$, and the operator expression for $U_t^{\Delta,V}$ is independent of the tangent basis.

\paragraph{Step 4: Finite-dimensional formula for the Skorokhod integral.}
\begin{lemma}[Computation of the Skorokhod integral]
\label{app:lem:gaussian-div}
Under Assumption~\ref{app:ass:finite}, set $U=U_t^{\Delta,V}$ and $u=\sum_{j=1}^q\langle U,e_j\rangle_{\R^q}h_j$. Then
\[
 \begin{aligned}
 D\langle U,e_i\rangle_{\R^q}&=\sum_{j=1}^q(\partial_jU)_i h_j
 \quad\text{a.s.},\qquad 1\le i\le q,\\
 \partial_jU&\in L^2(\Omega;\R^q),\qquad 1\le j\le q,\\
 u&\in\Dsp^{1,2}(H)\subset\Dom(D^*)
 \end{aligned}
\]
and
\begin{equation}
 D^*u=U^\top Z-\diver_ZU,\qquad
 \diver_ZU=\sum_{j=1}^q(\partial_jU)_j=\tr([D_zU])
 \label{app:eq:gaussian-div}
\end{equation}
Each term on the right-hand side belongs to $L^2(\Omega)$.
\end{lemma}
\begin{proof}
By assumption, $U_i:=\langle U,e_i\rangle_{\R^q}\in\Dsp^{1,2}$. Since $F_t^\Delta(x_0,\cdot)$ is $C^2$, the map $U$ is $C^1$ on the open set where $\gamma_t^\Delta$ is invertible. Locality of the derivative gives
\[
 \begin{aligned}
 DU_i&=\sum_{j=1}^q(\partial_jU)_i h_j\in L^2(\Omega;H),\\
 \E[\norm{\partial_jU}_{\R^q}^2]
 &=\sum_{i=1}^q\E[|\ip{DU_i}{h_j}_H|^2]<\infty
 \end{aligned}
\]
Orthonormality of the $h_j$ gives
\[
 \norm{u}_{1,2;H}^2
 =\sum_{i=1}^q\bigl(\E[|U_i|^2]+\E[\norm{DU_i}_H^2]\bigr)<\infty.
\]
Thus \eqref{app:eq:skorokhod-bound} implies $u\in\Dom(D^*)$.
By $D(a(X_0)F)=a(X_0)DF$ in Definition~\ref{app:def:malliavin-sobolev} and the duality relation, the product formula \eqref{app:eq:adjoint-product-supp} also holds for finite sums of $a(X_0)F$ with bounded measurable $a$ and $F\in\mathcal S$.
Choose $F_k$ in this dense subspace such that $F_k\to U_i$ in $\Dsp^{1,2}$. Write the product formula as $F_kW(h_i)=D^*(F_kh_i)+\ip{DF_k}{h_i}_H$. Its right-hand side converges in $L^2(\Omega)$ by \eqref{app:eq:skorokhod-bound}, while its left-hand side converges in probability to $U_iW(h_i)=U_i\langle Z,e_i\rangle_{\R^q}$. The limits therefore agree, and
\[
 U_i\langle Z,e_i\rangle_{\R^q}
 =D^*(U_i h_i)+\ip{DU_i}{h_i}_H\in L^2(\Omega)
\]
Summing over $i$ gives \eqref{app:eq:gaussian-div}.
\end{proof}

\paragraph{Algorithm output and the general target.}
The computed scalar and tangent-vector-valued targets therefore agree with the constructions in Section~\ref{app:supp:continuous}.
\begin{theorem}[Application of the general formulas to the GRW]
\label{app:thm:finite}
Under Assumption~\ref{app:ass:finite}, the scalar target in Step 4 is
\begin{equation}
 \begin{aligned}
 S_t^{\Delta,V}&=-(U_t^{\Delta,V})^\top Z+\diver_ZU_t^{\Delta,V}-\diver_gV(X_t^\Delta)\\
 &=-D^*u_t^{\Delta,V}-\diver_gV(X_t^\Delta).
 \end{aligned}
 \label{app:eq:teacher}
\end{equation}
and belongs to $L^2(\Omega)$. The weak identity \eqref{app:eq:exact-tested} in Theorem~\ref{app:thm:continuous} applies with $X=X_t^\Delta$. If $X_t^\Delta$ also has a positive $C^1$ density $p_t^\Delta$, then
\begin{equation}
 \E[S_t^{\Delta,V}\mid X_t^\Delta]=V\log p_t^\Delta(X_t^\Delta)\quad\text{a.s.}
 \label{app:eq:exact-score}
\end{equation}
If Assumption~\ref{app:ass:finite} holds for each $V_\ell$ satisfying \eqref{app:eq:continuous-parseval}, Corollary~\ref{app:cor:continuous-vector} applies to the output of \eqref{app:eq:implementation-teacher}.
Under the density assumption, the expected squared error decomposition in Proposition~\ref{app:prop:regression} also holds with $s=s_t^\Delta=\grad\log p_t^\Delta$.
\end{theorem}
\begin{proof}
By \eqref{app:eq:finite-cover-identification} and Lemma~\ref{app:lem:gaussian-div}, $u_t^{\Delta,V}$ is a covering in $\Dom(D^*)$, and \eqref{app:eq:teacher} holds.
Assumption~\ref{app:ass:finite} gives $\diver_gV(X_t^\Delta)\in L^2(\Omega)$.
The conclusions of Theorem~\ref{app:thm:continuous}, Corollary~\ref{app:cor:continuous-vector}, and Proposition~\ref{app:prop:regression} then apply, with the density assumption where required.
\end{proof}
This theorem shows that the conditional mean of the target equals the score of the GRW distribution for a fixed time partition.
Assume that its conditions, including the density assumption, hold almost surely with respect to the sampled training time $t\in(0,T]$. For a positive time weight $w(t)$, assume
\[
 \E\!\left[w(t)\left\{|S_t^\Delta|_g^2+
 |s_\theta(t,X_t^\Delta)|_g^2\right\}\right]<\infty
\]
The expectation is over the training time, initial data, and Gaussian input.
We can then multiply the decomposition \eqref{app:eq:regression} in Proposition~\ref{app:prop:regression} by $w(t)$ at each time and average over the training time.

\paragraph{Euclidean Brownian motion.}
For $\M=\R^n$ and $d=n$, we have $X_t^\Delta=X_0+\sigma\sum_{k=1}^{m_t}\sqrt{\Delta_k}Z_k$.
For a constant field $V=v$, the weight for the Gaussian input at step $k$ is $(U_t^{\Delta,v})_k=\sqrt{\Delta_k}v/(\sigma t)$, and both divergence terms vanish.
Reconstruction in the standard basis gives the usual Gaussian conditional score
\begin{equation}
 S_t^\Delta=-\frac{X_t^\Delta-X_0}{\sigma^2t}
 \label{app:eq:gaussian-check}
\end{equation}
\citep[Section 2.1]{mirafzali2025malliavin}.

\subsection{Regularization and stochastic divergence estimation}
\label{app:supp:numerical-options}
Covariance regularization stabilizes the linear solve.
For $\lambda>0$, replacing $[\gamma_t^\Delta]$ by $[\gamma_t^\Delta]+\lambda I_n$ changes the weight. In general, this introduces regularization bias in the conditional mean of the target relative to the GRW score.

To reduce the cost of computing the weight divergence, we use the Hutchinson estimator, which estimates a matrix trace by averaging quadratic forms of random vectors \citep{hutchinson1989}.
Let $A\in\R^{q\times q}$, and let the components of $\xi\in\R^q$ independently take the values $+1$ and $-1$ with equal probability.
Since $\E[\xi_i\xi_j]=\delta_{ij}$,
\begin{equation*}
 \E[\xi^\top A\xi]
 =\sum_{i,j=1}^q A_{ij}\E[\xi_i\xi_j]
 =\sum_{i=1}^q A_{ii}
 =\operatorname{tr}(A)
\end{equation*}

Apply this identity to the Jacobian of each column of the weight matrix $U(Z)$ used in Step~3.
When regularization is used, $U(Z)$ denotes the regularized weight, and $\rho_\ell$ is the divergence of its $\ell$th column.
Generate independent Rademacher vectors $\xi_1,\ldots,\xi_R\in\R^q$, independent of $(X_0,Z)$, and estimate $\rho_\ell$ by
\begin{equation*}
 \widehat{\rho}_\ell
 =
 \frac{1}{R}\sum_{r=1}^R
 \xi_r^\top
 \bigl(D_zU(Z)(\xi_r)\bigr)_{\cdot\ell}
\end{equation*}
Here $(\,\cdot\,)_{\cdot\ell}$ denotes the $\ell$th column.
Assume $(\partial_jU(Z))_{i\ell}\in L^1(\Omega)$ for every $i,j,\ell$.
Applying the trace identity with $(X_0,Z)$ fixed gives $\E[\widehat{\rho}_\ell\mid X_0,Z]=\rho_\ell$ a.s.

For fixed $(X_0,Z)$, let $A_\ell$ be the Jacobian of the $\ell$th column of $U$, with $(A_\ell)_{ij}=(\partial_jU(Z))_{i\ell}$.
Write $\operatorname{Var}_{\xi}$ for variance over the probes.
For a Rademacher vector $\xi$, the products $\xi_i\xi_j$, $i<j$, are centered and pairwise uncorrelated, each with variance one.
Independence of the $R$ probes therefore gives
\begin{equation}
 \operatorname{Var}_{\xi}(\widehat{\rho}_\ell)
 =\frac{1}{R}\sum_{1\le i<j\le q}
 \bigl((A_\ell)_{ij}+(A_\ell)_{ji}\bigr)^2.
 \label{app:eq:hutchinson-variance}
\end{equation}
Thus the conditional variance of the divergence estimator scales as $1/R$ for a fixed GRW input.

AutoDiff evaluates $R$ random-direction derivatives in place of the
$q$ coordinate-direction derivatives needed for the exact trace.
Conditional on fixed $(X_0,Z)$, the Rademacher estimator is unbiased for
the divergence of the chosen, possibly regularized weight, as shown above.

\section{Targets on specific manifolds}
\label{app:supp:manifold-examples}

We apply the algorithm in Section~\ref{app:supp:matrix-implementation} to $S^2$, $SO(3)$, and $\mathrm{SPD}(r)$. For each manifold, we specify the orthonormal frame for coordinates, the vector fields $V_\ell$ for score reconstruction, the right-hand side $V(x)$ of \eqref{app:eq:implementation-solve}, and the divergences $\diver_gV_\ell$.

\subsection{Local orthonormal frames on the sphere}
\label{app:supp:sphere-frame}

\begin{proposition}[Projected vector fields on the sphere]
\label{app:prop:sphere-fields}
Let $P(x)=I-xx^\top$ and $V_\ell(x)=P(x)e_\ell$, $\ell=1,2,3$. These globally smooth fields satisfy
\begin{equation}
 \sum_{\ell=1}^3g_x(v,V_{\ell}(x))V_{\ell}(x)=v
 \quad(v\in T_xS^2),\qquad
 \diver_{S^2}V_{\ell}(x)=-2x_{\ell}.
 \label{app:eq:sphere-fields-supp}
\end{equation}
\end{proposition}

\begin{proof}
Since $P(x)$ is the orthogonal projection onto $T_xS^2$, we have $\sum_{\ell=1}^3V_\ell V_\ell^\top=P^2=P$. This proves the reconstruction identity.

Next, $V_\ell(x)=e_\ell-x_\ell x$. For $w\in T_xS^2$, choose a smooth curve $x(s)$ in $S^2$ such that $x(0)=x$ and $\dot{x}(0)=w$. Since $V_\ell(x(s))=e_\ell-x_\ell(s)x(s)$,
\[
\left.\frac{d}{ds}\right|_{s=0}V_\ell(x(s))
=
-\dot{x}_\ell(0)x-x_\ell\dot{x}(0).
\]
Here $x_\ell(s)=\langle x(s),e_\ell\rangle_{\R^3}$ gives $\dot{x}_\ell(0)=\langle\dot{x}(0),e_\ell\rangle_{\R^3}=\langle w,e_\ell\rangle_{\R^3}=w_\ell$. Thus $DV_\ell(x)(w)=-w_\ell x-x_\ell w$.

The metric on $S^2$ is induced by the Euclidean metric on $\R^3$. Its Levi--Civita connection is therefore the orthogonal projection of the ambient derivative onto the tangent space, so $\nabla_wV_\ell=P(x)DV_\ell(x)(w)=-x_\ell w$. For an orthonormal basis $E_1,E_2$ of $T_xS^2$,
\[
\operatorname{div}_{S^2}V_\ell(x)
=
\sum_{a=1}^2 g_x(\nabla_{E_a}V_\ell,E_a)
=
-2x_\ell.
\]
\end{proof}

\paragraph{Tangent coordinates and the linear system.}
Let $x=X_t^\Delta\in S^2$ and choose a local orthonormal frame $b_1,b_2$ near $x$.
Set $B(x)=(b_1(x),b_2(x))\in\R^{3\times2}$. Then $B^\top B=I_2$ and $BB^\top=P(x)$.
This frame represents $\gamma_t^\Delta$ as a $2\times2$ matrix.
For the score representation in Section~\ref{app:supp:continuous}, we use the three fields $V_\ell(x)=P(x)e_\ell$, $\ell=1,2,3$.
Their coordinate representations are
\begin{equation}
 [D_zX_t^\Delta]_j^{\cdot}=B^\top\partial_jF_t^\Delta(X_0,Z),\qquad
 [V_\ell(x)]=B^\top e_\ell
 \label{app:eq:sphere-solve}
\end{equation}
Thus the right-hand side of \eqref{app:eq:implementation-solve} is $V(x)=B^\top$, and the linear system is $[\gamma_t^\Delta]C=B^\top$.
By Step 3 of Section~\ref{app:supp:covering-justification}, the resulting weights do not depend on the local frame.

In the implementation, we choose an index $i$ that minimizes $|x_i|$ and set $b_1=(x\times e_i)/|x\times e_i|$ and $b_2=x\times b_1$.
Ties are resolved by choosing the smallest index.

\subsection{A global orthonormal frame on $SO(3)$}
\label{app:supp:so3-frame}
Let $\mathfrak{so}(3)=\{A\in\R^{3\times3}:A^\top=-A\}$, with Frobenius inner product $\langle A,B\rangle_F=\tr(A^\top B)$.
Equip $SO(3)$ with the bi-invariant Riemannian metric $g_R(RA,RB)=\langle A,B\rangle_F$.
Choose a Frobenius orthonormal basis $E_1,E_2,E_3$ of $\mathfrak{so}(3)$ and set $V_\ell(R)=RE_\ell$.
The derivative of $R\exp(sE_\ell)$ at $s=0$ is $RE_\ell$, so $V_\ell(R)\in T_RSO(3)$.
Since $g_R(RE_\ell,RE_k)=\delta_{\ell k}$, these vectors form an orthonormal basis of the tangent space.

Let $R=X_t^\Delta$. Expand $\partial_jF_t^\Delta(X_0,Z)=\sum_{\ell=1}^3[D_zX_t^\Delta]_j^\ell RE_\ell$. The coefficients are
\begin{equation}
 [D_zX_t^\Delta]_j^\ell
 =g_R(\partial_jF_t^\Delta(X_0,Z),RE_\ell)
 =\tr\!\left((RE_\ell)^\top\partial_jF_t^\Delta(X_0,Z)\right)
 \label{app:eq:so3-solve}
\end{equation}
We also use $V_1,V_2,V_3$ in the score representation of Section~\ref{app:supp:continuous}.
In this frame, $[V_\ell(R)]=e_\ell$, so the right-hand side of \eqref{app:eq:implementation-solve} is $V(R)=I_3$. The linear system is therefore $[\gamma_t^\Delta]C=I_3$.

\begin{proposition}[Divergence of the fields on $SO(3)$]
\label{app:prop:so3-fields}
For each $\ell=1,2,3$, $\diver_gV_\ell=0$.
\end{proposition}
\begin{proof}
The map $\Phi_s(R)=R\exp(sE_\ell)$ satisfies $\Phi_0(R)=R$ and $\frac{d}{ds}\Phi_s(R)=\Phi_s(R)E_\ell=V_\ell(\Phi_s(R))$. It is therefore the flow of $V_\ell$. In particular, its derivative at $s=0$ is $RE_\ell=V_\ell(R)$.
Right multiplication by $\exp(sE_\ell)$ is an isometry of the bi-invariant metric, so it preserves Riemannian volume. Hence
\[
0=
\left.\frac{d}{ds}\right|_{s=0}\Phi_s^*(d\mathrm{vol}_g)
=
(\diver_g V_\ell)\,d\mathrm{vol}_g,
\]
and $\diver_gV_\ell=0$.
\end{proof}
After computing the column divergences $\rho_\ell$ by \eqref{app:eq:implementation-jvp}, we obtain
\begin{equation}
 S_\ell=-(U^\top Z)_\ell+\rho_\ell,\qquad
 S_t^\Delta=\sum_{\ell=1}^3S_\ell RE_\ell
 \label{app:eq:so3-teacher-implementation}
\end{equation}
To compute $D_zU(Z)(v)$, fix the initial value and differentiate the whole map $U(Z)$ in direction $v$ by AutoDiff. This includes its dependence on $R=F_t^\Delta(X_0,Z)$, the frame, and the solution of the linear system.

\subsection{The Cholesky frame on $\mathrm{SPD}(r)$}
\label{app:supp:spd-frame}
Let $\M=\mathrm{SPD}(r)$, where $r$ is the matrix size.
Use the affine-invariant metric $g_X(H,K)=\tr(X^{-1}HX^{-1}K)$.
The matrices $E_{ii}=e_ie_i^\top$ and $E_{ij}=(e_ie_j^\top+e_je_i^\top)/\sqrt2$, $i<j$, form an orthonormal basis of the symmetric matrices for the Frobenius inner product. We also index them by $\ell$.
For each $X\in\mathrm{SPD}(r)$, there is a unique lower triangular matrix $L$ with positive diagonal such that $X=LL^\top$.
We call $L$ the Cholesky factor of $X$ and write $L=\operatorname{chol}(X)$.
Define $V_\ell(X)=LE_\ell L^\top$.

\paragraph{Coordinates in the Cholesky frame.}
Let $n=r(r+1)/2$, and enumerate the upper triangular pairs $(i,j)$, $i\le j$, in lexicographic order to obtain $E_1,\ldots,E_n$.
The coordinates of $H\in T_X\mathrm{SPD}(r)$ in the Cholesky frame are
\begin{equation}
 [H]^\ell
 =g_X(H,V_\ell(X))
 =\tr(E_\ell L^{-1}HL^{-\top}),
 \qquad
 H=L\left(\sum_{\ell=1}^n[H]^\ell E_\ell\right)L^\top
 \label{app:eq:spd-frame-maps}
\end{equation}
The coordinates $[H]$ are the diagonal entries and $\sqrt2$ times the off-diagonal entries of $L^{-1}HL^{-\top}$, arranged in the chosen basis order.

Thus, at $X=X_t^\Delta$, the coordinates of $\partial_jF_t^\Delta(X_0,Z)$ are
\begin{equation}
 [D_zX_t^\Delta]_j^\ell
 =\tr\!\left(E_\ell L^{-1}
   (\partial_jF_t^\Delta(X_0,Z))L^{-\top}\right)
 \label{app:eq:spd-solve}
\end{equation}
The fields $V_\ell(X)=LE_\ell L^\top$ used in Section~\ref{app:supp:continuous} are the Cholesky frame itself, so $[V_\ell(X)]=e_\ell$.
The right-hand side of \eqref{app:eq:implementation-solve} is therefore $V(X)=I_n$, and the linear system is $[\gamma_t^\Delta]C=I_n$.
After computing the column divergences $\rho_\ell$ by \eqref{app:eq:implementation-jvp}, reconstruct the matrix-valued target as
\begin{equation}
 \begin{aligned}
 S_\ell&=-(U^\top Z)_\ell+\rho_\ell-\diver_gV_\ell(X),\\
 S_t^\Delta
 &=L\left(\sum_{\ell=1}^nS_\ell E_\ell\right)L^\top
 \end{aligned}
 \label{app:eq:spd-teacher-implementation}
\end{equation}
The divergence computation includes the dependence of $L=\operatorname{chol}(X_t^\Delta)$ on $Z$.
\begin{proposition}[Orthonormality and Riemannian divergence]
\label{app:prop:spd-frame}
The fields $V_\ell$ form a globally smooth orthonormal frame. With indices starting at 1,
\begin{equation}
 \diver_gV_{ii}=\frac{r+1-2i}{2},\qquad
 \diver_gV_{ij}=0\quad(i<j).
 \label{app:eq:spd-div-supp}
\end{equation}
\end{proposition}
\begin{proof}
The Cholesky factorization is smooth on $\mathrm{SPD}(r)$. Substitution and cyclicity of the trace give $g_X(V_\ell,V_b)=\tr(E_\ell E_b)=\delta_{\ell b}$.
In Frobenius orthonormal coordinates $y$ for symmetric matrices, the volume density is a constant multiple of $\det(X)^{-(r+1)/2}$.
Indeed, at $X=\operatorname{diag}(\lambda_1,\ldots,\lambda_r)$, the eigenvalues of the metric are $\lambda_i^{-2}$ and $(\lambda_i\lambda_j)^{-1}$, $i<j$. Their product is $\det(X)^{-(r+1)}$, and orthogonal conjugation gives the general case.
Thus, for a smooth symmetric-matrix-valued field $Y$,
\begin{equation}
 \diver_gY=\diver_yY-\frac{r+1}{2}\tr(X^{-1}Y).
 \label{app:eq:spd-volume-supp}
\end{equation}
At $X=I$, write $K(H)=D\operatorname{chol}(I)(H)$. This is the lower triangular part of $H$ with its diagonal entries halved.
For $V_E(X)=\operatorname{chol}(X)E\operatorname{chol}(X)^\top$,
\[
 DV_E(I)(H)=K(H)E+EK(H)^\top.
\]
When $E=E_{ii}$, each of the directions $H=E_{ii}$ and $H=E_{ij}$, $j>i$, contributes 1 to the coordinate divergence. All other basis directions contribute zero. Hence $\diver_yV_{ii}(I)=r-i+1$.
For off-diagonal $E$, all diagonal entries of the derivative matrix in the symmetric matrix basis vanish.
Equation~\eqref{app:eq:spd-volume-supp} gives
\[
 \diver_gV_{ii}(I)=r-i+1-\frac{r+1}{2},\qquad
 \diver_gV_{ij}(I)=0.
\]
Finally, for a lower triangular matrix $C$ with positive diagonal, $\Phi_C(X)=CXC^\top$ is an isometry and $\operatorname{chol}(CXC^\top)=C\operatorname{chol}(X)$.
This map preserves each field $V_\ell$ and its divergence.
Taking $C=\operatorname{chol}(X)$ transfers the values at $I$ to any $X$, which proves \eqref{app:eq:spd-div-supp}.
\end{proof}

\paragraph{Formula used to differentiate the exponential map.}
The SPD implementation evaluates the exponential map using the affine-invariant metric in Geomstats \citep{miolane2020geomstats}. For AutoDiff directional derivatives, it uses the equivalent formula
\[
 \Exp_X(H)=L\exp(L^{-1}HL^{-\top})L^\top,\qquad X=LL^\top
\]
The right-hand side is evaluated using the Cholesky factorization and matrix exponential.
We give AutoDiff a directional derivative rule based on this formula to avoid differentiating eigenvectors at repeated eigenvalues.
The rule includes the dependence on both $H$ and $X$.

\subsection{Conditions for the experimental GRWs}
\label{app:supp:grw-assumptions}
We check the geometric conditions for the mathematical GRWs defined by the exponential maps and vector fields in Sections~\ref{app:supp:sphere-frame}--\ref{app:supp:spd-frame}.
On $S^2$, $u(x)=P(x)$ and $\Exp_x(v)=\cos(|v|)x+\sin(|v|)v/|v|$, with its smooth extension at $v=0$.
On $SO(3)$, the update uses $\Exp_R(RA)=R\exp(A)$ and the smooth fields $RE_\ell$.
On $\mathrm{SPD}(r)$, both the Cholesky frame and the exponential formula above are smooth on their domains.
Finite composition therefore gives a smooth $F_t^\Delta(x_0,\cdot)$ for each fixed partition and $x_0$.
The piecewise choice of $B(x)$ on $S^2$ is only used for coordinates; it does not enter the GRW update, and the covering weight is independent of that choice by \eqref{app:eq:finite-cover-identification}.
The divergence formulas \eqref{app:eq:sphere-fields-supp}, Proposition~\ref{app:prop:so3-fields}, and \eqref{app:eq:spd-div-supp} give bounded, zero, and constant divergences, respectively. Hence $\diver_gV_\ell(X_t^\Delta)\in L^2(\Omega)$ in all three cases.

\paragraph{Invertibility on the tangent space.}
Condition on $X_0$ and all increments before the last step. Write $y$ for the resulting point, $a>0$ for the last noise scale, and $v=a\,u(y)z$ for its tangent increment. The map $u(y):\R^d\to T_y\M$ is onto in each construction. The derivative with respect to the last Gaussian increment is
\begin{equation}
 D_{z_{m_t}}F_t^\Delta
 =a\,d(\Exp_y)_v\circ u(y).
 \label{app:eq:last-increment-derivative}
\end{equation}
On $S^2$, the radial and transverse factors of $d(\Exp_y)_v$ are $1$ and $\sin(|v|)/|v|$. Rank loss occurs only at $|v|\in\{\pi,2\pi,\ldots\}$.
On $SO(3)$, write $v=yA$ and $\theta=\|A\|_F/\sqrt2$. The determinant of the differential of the matrix exponential, expressed by left translation, is $(\sin(\theta/2)/(\theta/2))^2$, with value $1$ at $\theta=0$. It vanishes only at $\theta\in\{2\pi,4\pi,\ldots\}$.
In both cases these are countable unions of spheres in the tangent coordinates and have zero probability under the nondegenerate tangent Gaussian law.
On $\mathrm{SPD}(r)$, the exponential from a fixed tangent space is a diffeomorphism, since the matrix exponential maps symmetric matrices diffeomorphically onto positive definite matrices and Cholesky congruence is invertible. Its differential is therefore nonsingular everywhere.
Thus the last-increment derivative has rank $n$ a.s.; so does the full $D_zX_t^\Delta$, and $\gamma_t^\Delta$ is invertible on $T_{X_t^\Delta}\M$ a.s.

\paragraph{Remaining density and moment conditions.}
The positive $C^1$ density of the finite-step law remains the density assumption of Theorem~\ref{app:thm:finite}.
\citet[Theorem~1, Section~3.2]{debortoli2022riemannian} assume smooth positive marginals for their continuous-time time-reversal formula; this is a condition on the continuous diffusion and does not establish the finite-step density condition here.
We also retain $\E[\|D_zX_t^\Delta\|_{\HS}^2]<\infty$ from Assumption~\ref{app:ass:grw-derivative} and $U_t^{\Delta,V_\ell}\in\Dsp^{1,2}(\R^q)$ from Assumption~\ref{app:ass:finite}.
Almost-sure invertibility alone does not control the contribution of samples with large inverse covariance, or the moments of the weight and its derivative. These moment conditions require further estimates; they do not follow from the geometric checks above.

\section{Details of the Earth data experiments}
\label{app:supp:earth}

\subsection{Data and comparison settings}\label{app:supp:earth-conditions}
We map the latitude and longitude coordinates of Earthquake (6,120 observations), Flood (4,875), and Volcano (827), distributed with the public implementation of \citet{debortoli2022riemannian}, to the unit sphere $S^2\subset\R^3$.
We compare Malliavin, Varadhan, Spectrum, and ISM with $\lambda_{\mathrm{time}}=0,5$ in the exponential factor $\exp(-\lambda_{\mathrm{time}}t)$.
For $\lambda_{\mathrm{time}}=0$, this factor is 1.
Each setting is trained for 100,000 updates with seeds $0,1,2$, giving 72 runs. We generate 16,384 points from each run and report both time-weight settings.

The coefficient $\lambda_{\mathrm{time}}$ is distinct from the covariance regularization coefficient $\lambda$ in Section~\ref{app:supp:numerical-options}.

Each run starts from a new initialization, with an $80/10/10$ train/validation/test split. Common training settings are summarized in Section~\ref{app:audited-settings}. Spectrum uses truncation $n_{\max}=10$ and 64-bit floating-point arithmetic. Generation uses EMA parameters and a 100-step reverse GRW.
The same seed controls the data split and training randomness, so the split is shared across methods at each seed.
The sample standard deviations describe variation across three runs, including variation in the data split and training randomness.
The reference pool is the full observed dataset, including training observations; the evaluation subsets are specified below. This measures reproduction of the observed distribution rather than held-out performance.

\subsection{MMD and bidirectional nearest-neighbor distances}
For each run, we sample 2,000 generated points without replacement. We also sample 2,000 observations without replacement for Earthquake and Flood, and use all 827 observations for Volcano.
For MMD$^2$, we use the chordal-distance kernel on the unit sphere,
\[
 k(x,y)=\exp\!\left(-\frac{\|x-y\|_2^2}{2\sigma_k^2}\right),
 \qquad \sigma_k=1
\]
For the generated set $G=\{x_i\}_{i=1}^{n_g}$ and observed set $O=\{y_j\}_{j=1}^{n_o}$, we compute the estimator without diagonal terms,
\begin{equation}
 \widehat{\mathrm{MMD}}^2
 =\frac{1}{n_g(n_g-1)}\sum_{i\ne i'}k(x_i,x_{i'})
 +\frac{1}{n_o(n_o-1)}\sum_{j\ne j'}k(y_j,y_{j'})
 -\frac{2}{n_g n_o}\sum_{i,j}k(x_i,y_j)
 \label{app:eq:earth-mmd}
\end{equation}
Here $n_g=2,000$ and $n_o=2,000$ for Earthquake and Flood, or 827 for Volcano.
The subsets are selected with evaluation seed 0, first from the generated set and then from the observed set.
The bandwidth and selection procedure are shared across all runs.
This diagonal-excluded estimator has the usual U-statistic form. It can be negative for finite samples; we report these values without truncation. Small negative estimates near zero do not establish an ordering of population discrepancies.

\begin{table}[tbp]
\centering
\caption{Earth data MMD$^2$ in units of $10^{-4}$. Values are means $\pm$ sample standard deviations across three seeds. We use the chordal RBF kernel on the unit sphere with bandwidth 1. The U-statistic form excludes diagonal terms and can be negative for finite samples.}
\label{tab:earth-mmd}
\small
\setlength{\tabcolsep}{5pt}
\begin{tabular}{@{}lcrrr@{}}
\toprule
Method & $\lambda_{\mathrm{time}}$ & Earthquake & Flood & Volcano \\
\midrule
Malliavin & 0 & $-1.24\pm2.57$ & $-3.27\pm0.66$ & $-4.77\pm1.79$ \\
Malliavin & 5 & $-1.31\pm2.06$ & $-3.05\pm0.98$ & $-4.50\pm2.09$ \\
Varadhan & 0 & $6.36\pm4.67$ & $8.78\pm2.16$ & $12.65\pm6.41$ \\
Varadhan & 5 & $6.24\pm4.59$ & $9.23\pm2.36$ & $13.55\pm5.77$ \\
ISM & 0 & $-1.59\pm1.72$ & $-3.01\pm0.83$ & $-4.65\pm1.65$ \\
ISM & 5 & $-1.47\pm1.96$ & $-3.08\pm1.00$ & $-4.97\pm1.15$ \\
Spectrum & 0 & $6.63\pm2.77$ & $3.19\pm3.24$ & $-0.66\pm1.87$ \\
Spectrum & 5 & $7.30\pm6.09$ & $3.30\pm3.26$ & $-0.06\pm3.16$ \\
\bottomrule
\end{tabular}
\end{table}

For nearest-neighbor (NN) distances, we use the spherical geodesic distance $d_{S^2}(x,y)=\arccos\langle x,y\rangle_{\R^3}$.
The generated-to-observed Mean and Max are
\begin{align}
 \mathrm{NN}_{\mathrm{mean}}(G\to O)
 &=\frac{1}{n_g}\sum_{i=1}^{n_g}\min_{1\le j\le n_o}d_{S^2}(x_i,y_j),\\
 \mathrm{NN}_{\mathrm{max}}(G\to O)
 &=\max_{1\le i\le n_g}\min_{1\le j\le n_o}d_{S^2}(x_i,y_j)
\end{align}
The observed-to-generated quantities are defined by exchanging $G$ and $O$.
The first direction measures proximity of generated points to observations; the second measures coverage of observations.
Distances are in radians. We clip inner products to $[-1,1]$ before evaluating $\arccos$.
NN subsets use separate random generators with seed 0 for generated points and seed 1 for observations.
Both directions and both statistics use the same subsets within each run.
MMD and NN use different procedures to select the observed subset. Max is also computed on these evaluation subsets.

\begin{table}[tbp]
\centering
\caption{Bidirectional NN Mean for Earth data, in units of $10^{-3}$ rad. Values are means $\pm$ sample standard deviations of the run-level mean NN distances across three seeds. G and O denote generated and observed sets.}
\label{app:tab:earth-nn-mean}
\footnotesize
\setlength{\tabcolsep}{3pt}
\begin{tabular}{@{}lcrrrrrr@{}}
\toprule
 & & \multicolumn{2}{c}{Earthquake} & \multicolumn{2}{c}{Flood} & \multicolumn{2}{c}{Volcano} \\
\cmidrule(lr){3-4}\cmidrule(lr){5-6}\cmidrule(lr){7-8}
Method & $\lambda_{\mathrm{time}}$ & G$\to$O & O$\to$G & G$\to$O & O$\to$G & G$\to$O & O$\to$G \\
\midrule
Malliavin & 0 & $24.29\pm1.19$ & $18.57\pm0.63$ & $31.83\pm0.30$ & $22.53\pm0.33$ & $20.43\pm1.33$ & $7.13\pm0.13$ \\
Malliavin & 5 & $16.63\pm0.62$ & $14.07\pm0.14$ & $19.91\pm0.88$ & $18.72\pm0.33$ & $30.90\pm0.37$ & $8.45\pm0.25$ \\
Varadhan & 0 & $17.01\pm0.69$ & $15.34\pm0.23$ & $21.56\pm0.56$ & $19.03\pm0.19$ & $24.53\pm0.71$ & $7.41\pm0.53$ \\
Varadhan & 5 & $15.82\pm0.25$ & $14.63\pm0.18$ & $19.25\pm0.26$ & $17.84\pm0.22$ & $30.10\pm0.67$ & $8.30\pm0.38$ \\
ISM & 0 & $15.84\pm0.06$ & $13.35\pm0.74$ & $17.84\pm0.45$ & $16.99\pm0.16$ & $39.13\pm0.15$ & $10.17\pm0.39$ \\
ISM & 5 & $16.39\pm0.50$ & $13.55\pm0.33$ & $18.61\pm0.73$ & $17.03\pm0.28$ & $37.56\pm0.17$ & $9.55\pm0.26$ \\
Spectrum & 0 & $56.42\pm0.76$ & $22.77\pm0.30$ & $53.24\pm3.08$ & $24.93\pm1.05$ & $101.66\pm4.47$ & $19.67\pm1.54$ \\
Spectrum & 5 & $57.14\pm2.00$ & $22.48\pm0.86$ & $53.02\pm2.47$ & $24.42\pm0.81$ & $100.28\pm4.59$ & $18.37\pm1.58$ \\
\bottomrule
\end{tabular}
\end{table}

\begin{table}[tbp]
\centering
\caption{Bidirectional NN Max for Earth data, in radians. Values are means $\pm$ sample standard deviations of the run-level maximum NN distances across three seeds. G and O denote generated and observed sets.}
\label{app:tab:earth-nn-max}
\footnotesize
\setlength{\tabcolsep}{3pt}
\begin{tabular}{@{}lcrrrrrr@{}}
\toprule
 & & \multicolumn{2}{c}{Earthquake} & \multicolumn{2}{c}{Flood} & \multicolumn{2}{c}{Volcano} \\
\cmidrule(lr){3-4}\cmidrule(lr){5-6}\cmidrule(lr){7-8}
Method & $\lambda_{\mathrm{time}}$ & G$\to$O & O$\to$G & G$\to$O & O$\to$G & G$\to$O & O$\to$G \\
\midrule
Malliavin & 0 & $0.419\pm0.071$ & $0.545\pm0.107$ & $0.385\pm0.100$ & $0.387\pm0.061$ & $0.373\pm0.107$ & $0.222\pm0.017$ \\
Malliavin & 5 & $0.388\pm0.065$ & $0.456\pm0.190$ & $0.284\pm0.167$ & $0.519\pm0.009$ & $0.127\pm0.012$ & $0.238\pm0.093$ \\
Varadhan & 0 & $0.310\pm0.005$ & $0.568\pm0.097$ & $0.361\pm0.009$ & $0.334\pm0.135$ & $0.171\pm0.082$ & $0.241\pm0.083$ \\
Varadhan & 5 & $0.322\pm0.019$ & $0.569\pm0.099$ & $0.242\pm0.039$ & $0.301\pm0.090$ & $0.153\pm0.013$ & $0.233\pm0.092$ \\
ISM & 0 & $0.343\pm0.057$ & $0.326\pm0.108$ & $0.239\pm0.134$ & $0.514\pm0.019$ & $0.259\pm0.054$ & $0.224\pm0.099$ \\
ISM & 5 & $0.383\pm0.028$ & $0.502\pm0.186$ & $0.423\pm0.051$ & $0.502\pm0.021$ & $0.471\pm0.294$ & $0.219\pm0.098$ \\
Spectrum & 0 & $0.450\pm0.097$ & $0.459\pm0.103$ & $0.579\pm0.143$ & $0.277\pm0.074$ & $0.614\pm0.172$ & $0.163\pm0.028$ \\
Spectrum & 5 & $0.462\pm0.028$ & $0.380\pm0.096$ & $0.486\pm0.047$ & $0.226\pm0.126$ & $0.541\pm0.045$ & $0.175\pm0.041$ \\
\bottomrule
\end{tabular}
\end{table}

\subsection{Differences between metrics}
Tables~\ref{app:tab:earth-nn-mean} and \ref{app:tab:earth-nn-max} average each run's Mean or Max across three seeds.
For Volcano, Malliavin has the lowest Mean in both directions at $\lambda_{\mathrm{time}}=0$, whereas its generated-to-observed Max is lowest at $\lambda_{\mathrm{time}}=5$.
For Flood, changing to $\lambda_{\mathrm{time}}=5$ reduces the Mean in both directions but increases the observed-to-generated Max.
Time weighting therefore has different effects on average proximity and the most distant points.

MMD measures distributional differences through the chosen kernel, while NN measures local proximity between evaluation sets.
We use both metrics to compare generation quality at the same number of training updates.

\subsection{Spherical plots of generated samples}
\begin{figure}[tp]
\centering
\includegraphics[page=1,width=\textwidth]{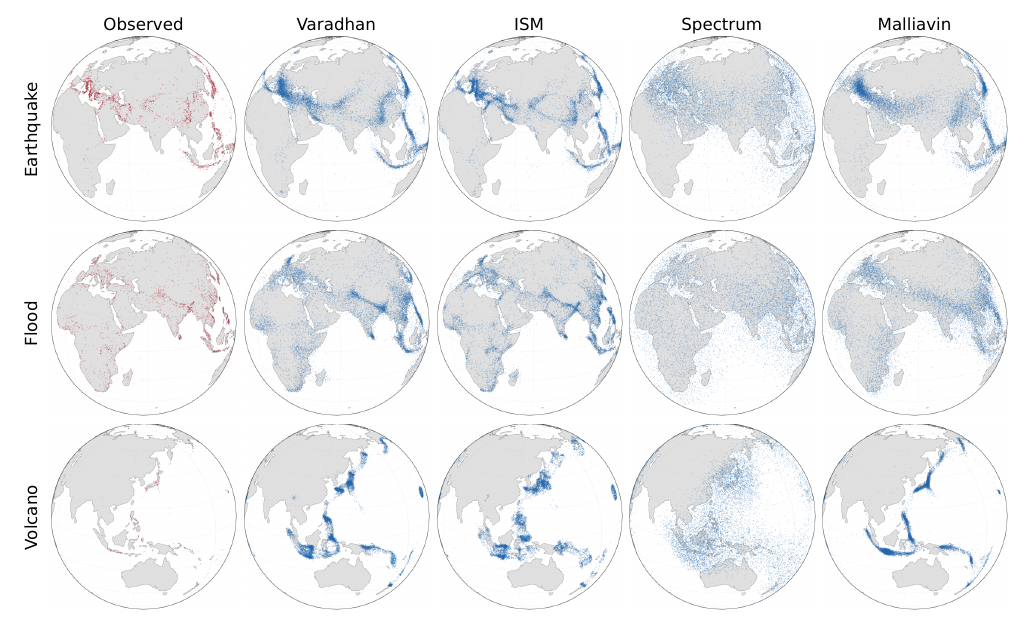}
\caption{Earth data on the sphere at training seed 0 and $\lambda_{\mathrm{time}}=0$. Rows show Earthquake, Flood, and Volcano; columns show Observed, Varadhan, ISM, Spectrum, and Malliavin. Each row uses a shared viewpoint.}
\label{app:fig:earth-generation-zero}
\end{figure}

\begin{figure}[tp]
\centering
\includegraphics[page=2,width=\textwidth]{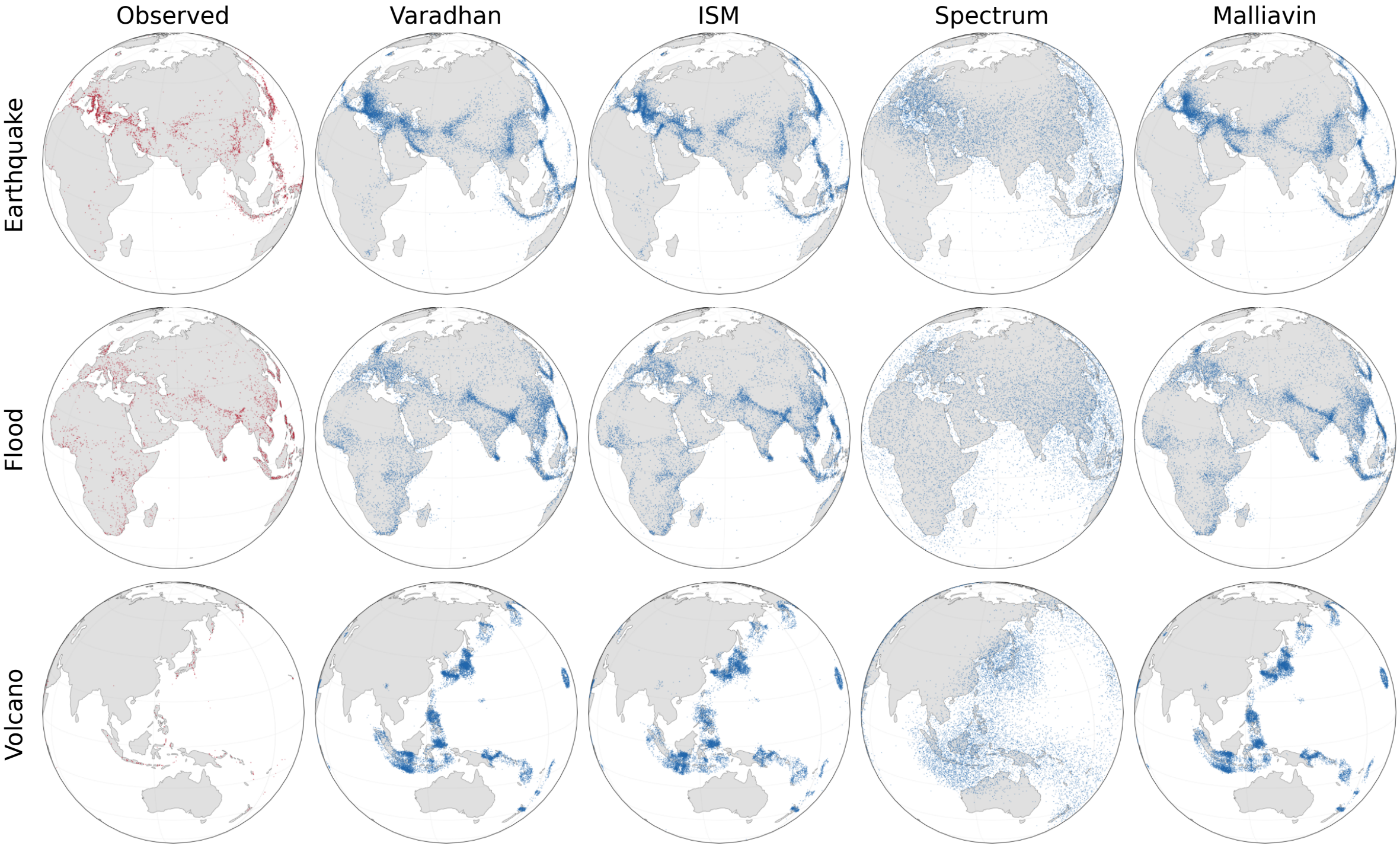}
\caption{Earth data on the sphere at training seed 0 and $\lambda_{\mathrm{time}}=5$. Plot settings and observations are the same as in Figure~\ref{app:fig:earth-generation-zero}.}
\label{app:fig:earth-generation-five}
\end{figure}

Figures~\ref{app:fig:earth-generation-zero} and \ref{app:fig:earth-generation-five} show saved spherical plots for all four methods at training seed 0.
The viewpoint is shared within each dataset. Red points are all observations, and blue points are the 16,384 generated samples from each run.
These plots illustrate the locations of geographic concentrations. MMD and NN provide the quantitative comparisons.

\section{Details of the $SO(3)$ experiments}
\label{app:supp:so3}

\subsection{Training runs and common evaluation settings}
We evaluate 18 settings: Varadhan, Malliavin, and ISM; exponential-factor coefficients $\lambda_{\mathrm{time}}=0,5$; and training seeds $0,1,2$.
We use the checkpoint at 100,000 updates for each setting.

The target is an equally weighted mixture of 32 wrapped Gaussian components. Component centers are sampled uniformly on $SO(3)$, and tangent-space Gaussian precisions are sampled from a Gamma distribution with shape 100 and rate 1 (the standard deviation is the inverse square root of the precision). The target-distribution seed is fixed to 0 and shared across all settings. Samples from this synthetic distribution are generated during training.
Each run generates 16,384 rotation matrices using EMA parameters, a 100-step reverse GRW, and the shared generation seed 0.
We independently generate 16,384 reference samples from the same target distribution with seed 10,000 and share them across all runs.
With evaluation seed 0, we select 2,000 generated and then 2,000 reference samples without replacement. All metrics use these subsets.
Table entries report means across three training seeds; the values after $\pm$ are sample standard deviations across seeds.

\subsection{Distance and bidirectional NN statistics}
For $R,Q\in SO(3)$, we use the distance associated with the Frobenius bi-invariant metric,
\begin{equation}
 d(R,Q)=\sqrt2\,\arccos\!\left(\frac{\operatorname{tr}(R^\top Q)-1}{2}\right)
 \label{app:eq:so3-eval-distance}
\end{equation}
We clip the argument of $\arccos$ to $[-1,1]$.
This distance is the Frobenius norm of the matrix logarithm for the shortest rotation and equals $\sqrt2$ times the rotation angle. Its scale therefore differs from the angular distance in the sphere experiments.

For the generated set $G$ and reference set $R_{\mathrm{ref}}$, the generated-to-reference distances are the minimum distances from each generated point to the reference set. The reverse direction is defined analogously.
For each direction, we compute the Mean, Median, and Max of 2,000 NN distances, and then average each statistic across three training seeds.

\begin{table}[tbp]
\centering
\caption{Bidirectional NN statistics on $SO(3)$, all in units of $10^{-3}$. Values are means $\pm$ sample standard deviations of each statistic across three training seeds.}
\label{app:tab:so3-nn-all}
\footnotesize
\setlength{\tabcolsep}{2.5pt}
\begin{tabular}{@{}lcrrrrrr@{}}
\toprule
 & & \multicolumn{3}{c}{Generated$\to$Reference} & \multicolumn{3}{c}{Reference$\to$Generated} \\
\cmidrule(lr){3-5}\cmidrule(lr){6-8}
Method & $\lambda_{\mathrm{time}}$ & Mean & Median & Max & Mean & Median & Max \\
\midrule
Varadhan & 0 & $60.73\pm0.28$ & $52.99\pm0.32$ & $525.85\pm232.48$ & $60.85\pm0.26$ & $54.39\pm0.45$ & $261.98\pm0.36$ \\
Varadhan & 5 & $60.47\pm0.21$ & $52.94\pm0.06$ & $404.15\pm249.85$ & $60.57\pm0.37$ & $54.16\pm0.30$ & $261.21\pm6.81$ \\
Malliavin & 0 & $61.14\pm0.41$ & $52.64\pm0.43$ & $546.87\pm78.47$ & $60.72\pm0.13$ & $54.09\pm0.31$ & $259.76\pm6.55$ \\
Malliavin & 5 & $60.61\pm0.56$ & $53.06\pm0.33$ & $369.57\pm106.85$ & $60.71\pm0.34$ & $54.26\pm0.43$ & $258.21\pm3.69$ \\
ISM & 0 & $63.01\pm0.36$ & $53.32\pm0.25$ & $582.23\pm100.50$ & $60.78\pm0.11$ & $54.23\pm0.33$ & $257.16\pm0.62$ \\
ISM & 5 & $68.03\pm3.76$ & $54.68\pm0.36$ & $946.78\pm448.47$ & $61.19\pm0.38$ & $54.93\pm0.22$ & $247.85\pm1.77$ \\
\bottomrule
\end{tabular}
\end{table}

\subsection{Distributional comparison by MMD}
Treat rotation matrices as points in $\R^9$ and use the Gaussian kernel based on their Frobenius distance,
\begin{equation}
 k(R,Q)=\exp\!\left(-\frac{\|R-Q\|_F^2}{2\sigma_k^2}\right),
 \qquad \sigma_k=1
 \label{app:eq:so3-mmd-kernel}
\end{equation}
This is the restriction of a positive definite Euclidean kernel to $SO(3)$.
We compute MMD$^2$ with the same unbiased estimator as \eqref{app:eq:earth-mmd}, without diagonal terms.
Finite-sample negative values are reported without truncation.
The bandwidth is shared across runs and is not selected from the evaluation results.

We use the saved generated and reference samples from the NN evaluation and select 2,000 points from each with the same evaluation seed and selection order.
Kernel sums are computed in float64. The reported standard deviation is the sample standard deviation of the three run-level MMD$^2$ values.
A Gaussian function of the geodesic distance on $SO(3)$ is not a positive definite kernel \citep{li2024geodesic}, so we use \eqref{app:eq:so3-mmd-kernel} for MMD$^2$.

\begin{table}[tbp]
\centering
\caption{$SO(3)$ MMD$^2$ in units of $10^{-4}$. Values are means $\pm$ sample standard deviations across three training seeds. We use the Gaussian kernel with bandwidth 1 and the unbiased estimator without diagonal terms.}
\label{tab:so3-generation}
\small
\setlength{\tabcolsep}{5pt}
\begin{tabular}{@{}lcr@{}}
\toprule
Method & $\lambda_{\mathrm{time}}$ & MMD$^2$ \\
\midrule
Varadhan & 0 & $1.09\pm0.19$ \\
Varadhan & 5 & $1.35\pm0.33$ \\
Malliavin & 0 & $3.45\pm0.10$ \\
Malliavin & 5 & $3.17\pm0.17$ \\
ISM & 0 & $3.65\pm0.26$ \\
ISM & 5 & $3.25\pm0.30$ \\
\bottomrule
\end{tabular}
\end{table}

\subsection{Marginal distributions of angular coordinates}
\begin{figure}[tp]
\centering
\includegraphics[page=3,width=\textwidth]{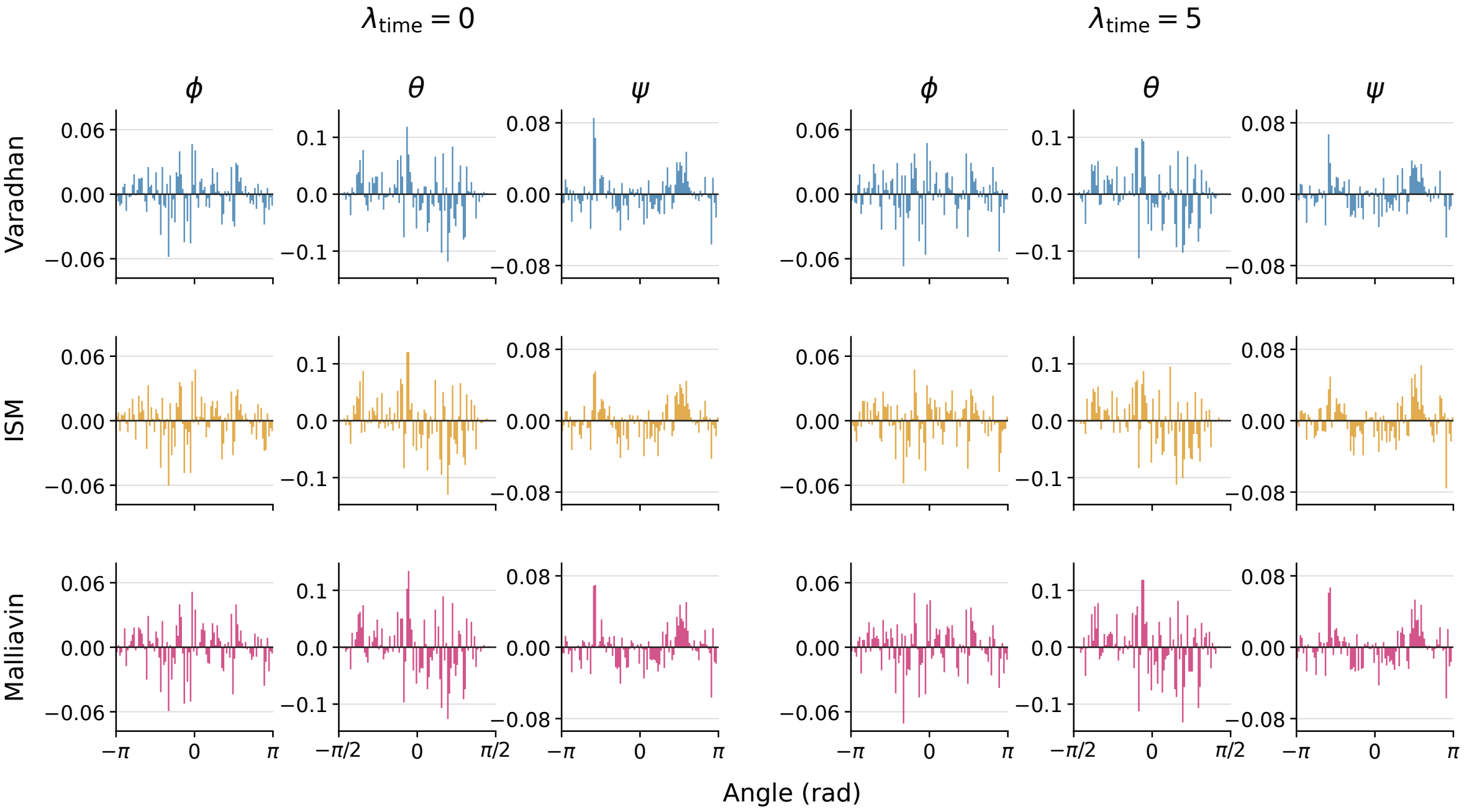}
\caption{Differences between normalized histograms of the angular coordinates on $SO(3)$ (generated minus reference, training seed 0). Left: $\lambda_{\mathrm{time}}=0$; right: $\lambda_{\mathrm{time}}=5$. Rows show Varadhan, ISM, and Malliavin; columns show $\phi,\theta,\psi$ for each time weight. Each angle uses a common symmetric vertical scale across methods and weights.}
\label{app:fig:so3-differences}
\end{figure}

From the saved samples at training seed 0, compute the Tait--Bryan angles
\[
 \phi=\operatorname{atan2}(-R_{23},R_{33}),\qquad
 \theta=\arcsin(R_{13}),\qquad
 \psi=\operatorname{atan2}(-R_{12},R_{11})
\]
We divide each interval, $\phi,\psi\in[-\pi,\pi]$ and $\theta\in[-\pi/2,\pi/2]$, into 100 equal bins and use all 16,384 samples to form histograms with integral 1.
Values of $R_{13}$ outside $[-1,1]$ due to numerical error are clipped to that interval.
All methods and both time weights use the same bins and reference samples, with a shared vertical scale for each angle.
The histograms estimate the marginal densities with respect to Lebesgue measure in each angular coordinate.
Figure~\ref{app:fig:so3-differences} shows the difference between the normalized histograms of generated and reference samples.

\subsection{Hutchinson probe ablation}
\label{app:supp:so3-probe-ablation}
We compare $R=1,4,8$ Rademacher Hutchinson probes for Malliavin on
$SO(3)$ at $\lambda_{\mathrm{time}}=0$, using training seeds $0,1,2$
and 100,000 updates per run.
We reuse the $R=1$ runs from the main comparison and train additional
models for $R=4,8$.
Only the probe count changes: the target distribution, network,
optimizer, diffusion schedule, GRW discretization, covariance
regularization, EMA, and all other training and evaluation settings
are held fixed.
Generation and evaluation follow the same procedure described above,
with the same target-distribution, generation, reference, and evaluation seeds.
Table~\ref{app:tab:so3-probe-ablation} summarizes the results.

\begin{table}[!hbp]
\centering
\caption{Effect of the number of Rademacher Hutchinson probes on the
$SO(3)$ Malliavin model at $\lambda_{\mathrm{time}}=0$.
Values are means $\pm$ sample standard deviations across three
training seeds. MMD$^2$ is reported in units of $10^{-4}$ and
NN distances in units of $10^{-3}$.}
\label{app:tab:so3-probe-ablation}
\small
\setlength{\tabcolsep}{5pt}
\begin{tabular}{@{}crrrr@{}}
\toprule
 & & \multicolumn{2}{c}{Generated$\to$Reference} & Reference$\to$Generated \\
\cmidrule(lr){3-4}
$R$ & MMD$^2$ & NN Mean & NN Max & NN Mean \\
\midrule
1 & $3.45\pm0.10$ & $61.14\pm0.41$ & $546.87\pm78.47$ & $60.72\pm0.13$ \\
4 & $3.32\pm0.13$ & $60.78\pm0.32$ & $398.44\pm51.20$ & $60.73\pm0.14$ \\
8 & $3.19\pm0.33$ & $61.04\pm0.58$ & $444.42\pm133.14$ & $60.68\pm0.21$ \\
\bottomrule
\end{tabular}
\end{table}

Increasing the number of probes reduces the conditional variance of
the Hutchinson divergence estimator for fixed $(X_0,Z)$, as shown in
Section~\ref{app:supp:numerical-options}.
The mean MMD$^2$ decreases modestly as $R$ increases, but the improvement
is not consistent across individual training seeds.
The mean bidirectional NN distances remain nearly unchanged.
The generated-to-reference maximum NN distance is smaller for $R=4$
than for $R=1$ at all three seeds; however, this is an extreme-value
statistic and is not used alone to select the main setting.
Overall, increasing the probe count does not yield a consistent
improvement across the generation metrics, so we retain $R=1$ for
the main comparisons.

\section{Details of the NYC Taxi experiments}
\label{app:supp:taxi}

\subsection{Data split, training, and generation}
We use the public SPD-DDPM data \citep{li2024spd}\footnote{\url{https://github.com/li-yun-chen/SPD-DDPM}} to generate $X\in\mathrm{SPD}(10)$ conditioned on 13-dimensional covariates $c$.
In preliminary experiments, we split the 7,600 public training examples into 6,460 training and 1,140 validation examples.
For Malliavin at training seed 0, we compare $\lambda_{\mathrm{time}}\in\{0,5\}$ and select $\lambda_{\mathrm{time}}=0$ by the squared AIRM error of the Fr\'echet mean on 100 validation conditions.
Varadhan and ISM also use $\lambda_{\mathrm{time}}=0$ in the final comparison.
The 1,159 public test examples are used for final evaluation.
For final training, Varadhan, ISM, and Malliavin use all 7,600 training examples, seeds $0,1,2$, and 100,000 updates per run.

Training and generation use 64-bit floating-point arithmetic. The final fit has no validation partition.

We generate 20 SPD matrices per test condition using EMA parameters and a 64-step reverse GRW.
The generation seed is 123. Random keys are assigned by test index and shared across methods and training seeds.
The initial distribution of the reverse process is obtained by applying the forward GRW to the empirical distribution of training SPD matrices.
Selection of the initial SPD matrix is independent of $c$.
A generated matrix $X$ is accepted when its entries and computed eigenvalues are finite, its smallest computed eigenvalue is positive, and
$\max_{i,j}|X_{ij}-X_{ji}|\le 10^{-10}\max_{i,j}|X_{ij}|$;
we additionally require a finite computed eigenvalue ratio $\lambda_{\max}(X)/\lambda_{\min}(X)$ and a finite $\log|\det X|$ not exceeding the logarithm of the largest finite 64-bit floating-point value.
Failed linear-algebra computations lead to rejection.
Invalid samples are rejected and replaced, with at most 40 attempts per condition.
The reported generation metrics are therefore conditional on valid SPD samples.

\subsection{Evaluation metrics}
\label{app:taxi:metrics}
The affine-invariant Riemannian metric (AIRM) gives the distance
\begin{equation}
 d_{\mathrm{AI}}(A,B)
 =\bigl\|\log(A^{-1/2}BA^{-1/2})\bigr\|_{F}
 \label{app:eq:taxi-airm}
\end{equation}
For the 20 generated samples $\widehat X_{c,1},\ldots,\widehat X_{c,20}$ at test condition $c$, define the Fr\'echet mean
\[
 \widehat M_c=\operatorname*{arg\,min}_{M\in\mathrm{SPD}(10)}
 \frac1{20}\sum_{j=1}^{20}d_{\mathrm{AI}}(M,\widehat X_{c,j})^2
\]
The main metric averages $d_{\mathrm{AI}}(\widehat M_c,X_c)^2$ over all 1,159 conditions, where $X_c$ is the ground-truth matrix.
We also report the Frobenius errors of the Fr\'echet mean and arithmetic mean against $X_c$.

Additional distributional metrics are the biased MMD squared estimator and bidirectional NN distances based on the log-Euclidean distance $d_{\mathrm{LE}}(A,B)=\|\log A-\log B\|_F$.
For each run of each of the three methods, a fixed random procedure selects 2,000 of the 23,180 generated samples for comparison with all 1,159 test matrices.
The MMD kernel is
\begin{equation}
 k(A,B)=\exp\!\left(-\frac{d_{\mathrm{LE}}(A,B)^2}{2\sigma_k^2}\right)
 \label{app:eq:taxi-kernel}
\end{equation}
where $\sigma_k^2$ is fixed to the median of the positive squared log-Euclidean distances between test matrices.
The bandwidth is shared across all runs.
For generated matrices $\{A_i\}_{i=1}^{n_g}$ and test matrices $\{B_j\}_{j=1}^{n_e}$, the biased MMD squared estimator is
\begin{equation}
 \widehat{\mathrm{MMD}}^{2}
 =\frac1{n_g^2}\sum_{i,i'}k(A_i,A_{i'})
  +\frac1{n_e^2}\sum_{j,j'}k(B_j,B_{j'})
  -\frac{2}{n_g n_e}\sum_{i,j}k(A_i,B_j)
 \label{app:eq:taxi-mmd}
\end{equation}
with $n_g=2,000$ and $n_e=1,159$.
The generated-to-test NN distance is $n_g^{-1}\sum_i\min_j d_{\mathrm{LE}}(A_i,B_j)$; the reverse direction is defined analogously.
These metrics compare marginal distributions pooled over conditions. The main metric evaluates conditional prediction accuracy.
We compute each metric per run and report its mean and sample standard deviation across three training seeds. The standard deviation measures variation across seeds.

\subsection{Numerical computation}
\label{app:taxi:numerics}
The Fr\'echet mean stopping criterion is a gradient norm of $10^{-6}$.
All methods use the same implementation, which computes the whitened matrix logarithm from the SVD of Cholesky factors.
We first allow 128 iterations for every condition. Conditions with failed AIRM distance evaluations or Fr\'echet means that reach the iteration limit are reevaluated using the same saved samples.
For reevaluation, we retain the stopping tolerance, allow 4,096 iterations, and compute AIRM distances from singular values of relative Cholesky factors.
Successful results are retained; no clipping, jitter, or additional sample generation is used.

Evaluation is complete for all 1,159 conditions at all training seeds of the three methods, and every Fr\'echet mean satisfies the stopping criterion.
Reevaluation was needed for seven conditions of ISM at seed 1: two distance-computation errors and five iteration-limit terminations.
All seven were resolved, with at most 1,283 iterations needed to reach the stopping tolerance.
Malliavin rejected no samples at any seed.
Varadhan rejected one sample at seed 0 (approximately $0.0043\%$ of attempts) and none at the other seeds.
The rejection rate for ISM at seed 1 was approximately $1.38\%$.

\begin{table}[t]
\centering
\caption{NYC Taxi evaluation on all 1,159 test conditions. Values are means $\pm$ sample standard deviations across three training seeds. Lower is better for every metric. MMD$^2$ and NN distances compare marginal distributions pooled over conditions.}
\label{app:tab:taxi-all}
\small
\setlength{\tabcolsep}{5pt}
\begin{tabular}{@{}lrrr@{}}
\toprule
Metric & Varadhan & ISM & Malliavin \\
\midrule
Fr\'echet AIRM$^2$ & $3.0936\pm0.0473$ & $4.8536\pm0.1285$ & $2.9773\pm0.0346$ \\
Fr\'echet Frobenius & $11.041\pm0.073$ & $11.455\pm0.353$ & $10.988\pm0.102$ \\
Arithmetic mean Frobenius & $13.633\pm0.856$ & $(6.446\pm11.165)\times10^9$ & $11.570\pm0.509$ \\
MMD$^2$ & $0.5325\pm0.0060$ & $0.6121\pm0.0037$ & $0.4993\pm0.0035$ \\
Generated$\to$test NN & $3.602\pm0.059$ & $4.987\pm0.213$ & $3.308\pm0.021$ \\
test$\to$GeneratedNN & $1.914\pm0.046$ & $3.122\pm0.124$ & $1.809\pm0.044$ \\
\bottomrule
\end{tabular}
\end{table}

Table~\ref{app:tab:taxi-all} compares all metrics.
ISM has a large Frobenius error for the arithmetic mean and large variation across training seeds.
Its Fr\'echet mean Frobenius error is substantially smaller.

\subsection{Observed and predicted matrices}
\begin{figure}[tp]
\centering
\includegraphics[page=4,width=\textwidth]{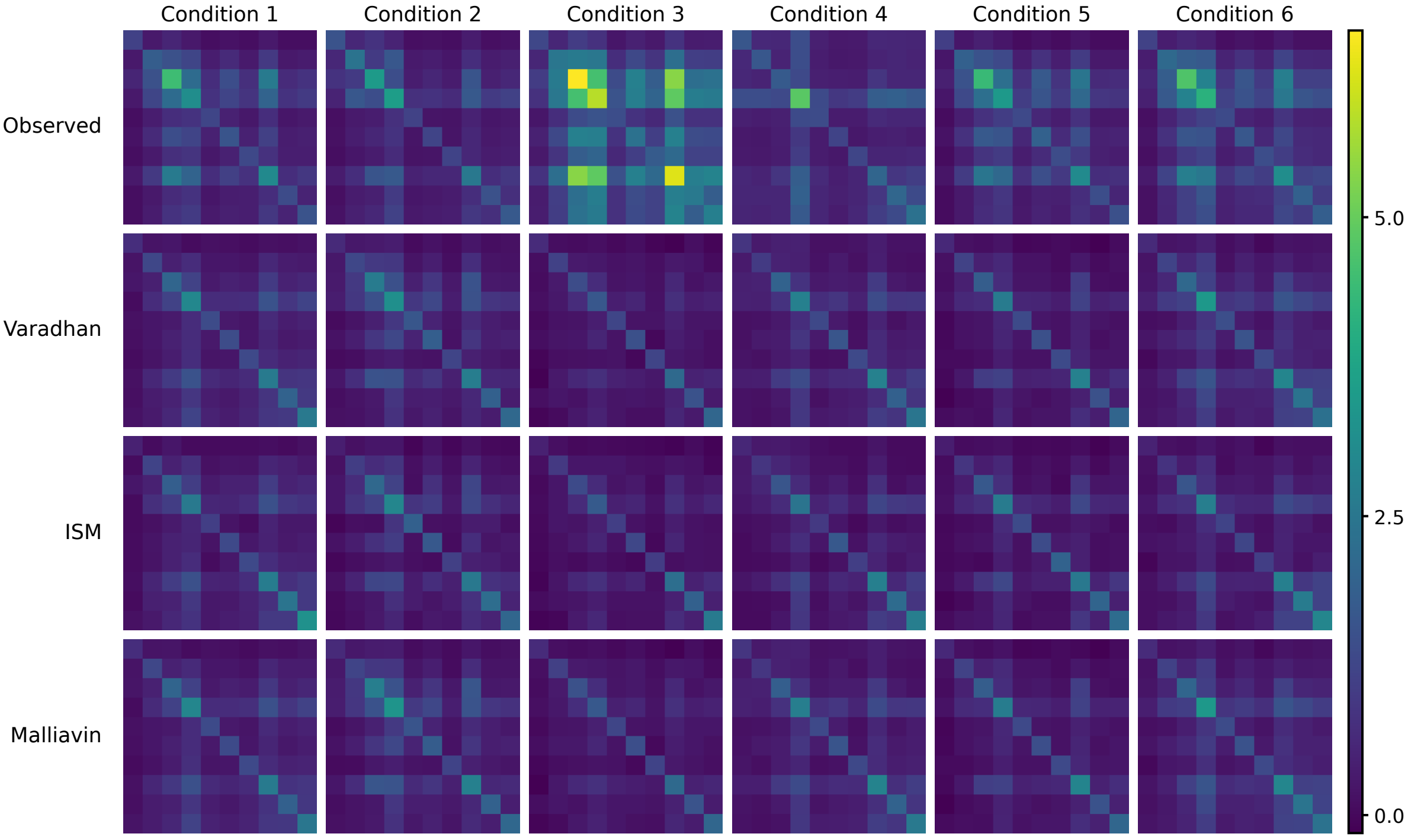}
\caption{Observed matrices and AIRM Fr\'echet means of 20 generated samples for six NYC Taxi test conditions, at training seed 0. Columns are Condition 1--6; rows are Observed, Varadhan, ISM, and Malliavin. Colors show matrix entries on a common scale.}
\label{app:fig:taxi-means}
\end{figure}

\begin{figure}[tp]
\centering
\includegraphics[page=5,width=\textwidth]{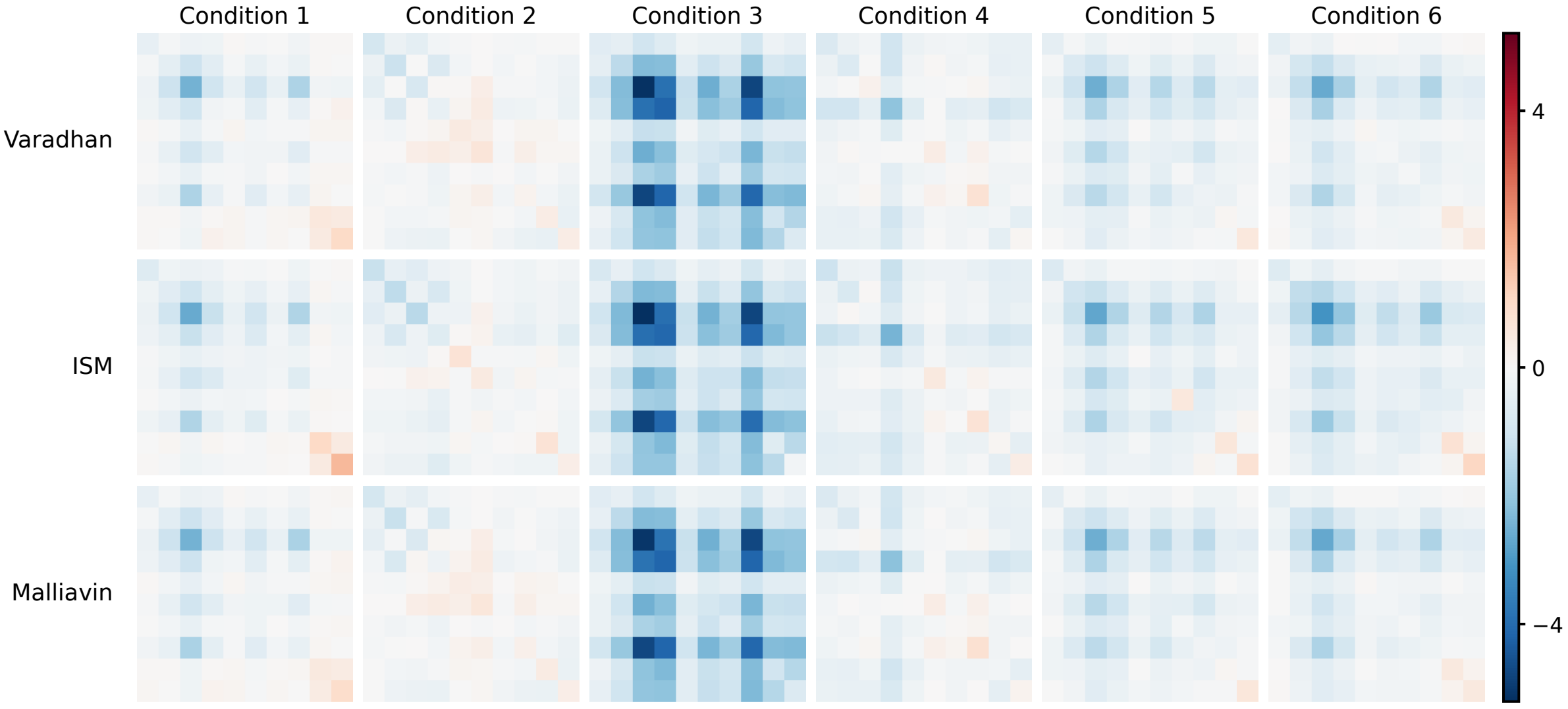}
\caption{Entrywise prediction errors for Figure~\ref{app:fig:taxi-means}: Fr\'echet mean minus observed matrix. Columns are Condition 1--6; rows are Varadhan, ISM, and Malliavin. All panels use a common color scale centered at zero.}
\label{app:fig:taxi-residuals}
\end{figure}

Figure~\ref{app:fig:taxi-means} compares predictions for the first six test conditions using Varadhan, ISM, and Malliavin at training seed 0.
For each condition, we show the AIRM Fr\'echet mean of 20 generated samples next to the observed matrix.
Condition 1--6 corresponds to test indices 0000--0005, or rows 7600--7605 of the original data.
Each heatmap shows the entries of a $10\times10$ matrix, with a common color scale across six conditions, three methods, and the observations.
Figure~\ref{app:fig:taxi-residuals} shows the entrywise difference between each Fr\'echet mean and the observed matrix, using a common color scale centered at zero.

All 18 Fr\'echet means for the three methods and six conditions satisfy the stopping criterion and were checked against the saved squared AIRM errors.

\clearpage
\section{Training settings and computing environments}\label{app:audited-settings}
Table~\ref{tab:audited-settings} summarizes the main training settings for the 100,000-update comparisons. We use Adam with initial learning rate $2\times10^{-4}$ and cosine decay to zero, preceded by linear warmup for Earth and $SO(3)$. Following \citet{debortoli2022riemannian}, the experiments use a time-dependent linear diffusion schedule on $[0,1]$. The implementation uses the deterministic increment variances specified below. Dataset-specific and generation settings are given in Sections~\ref{app:supp:earth}--\ref{app:supp:taxi}.

\begin{table*}[htbp]
\centering\small
\begin{tabular}{llll}
\toprule
Setting & Earth & $SO(3)$ & NYC Taxi \\
\midrule
Hidden layers (width $\times$ depth) & $512\times5$ & $512\times5$ & $128\times3$ \\
Activation & sine & sine & swish \\
Batch size & 512 & 512 & 8 \\
Training updates & 100,000 & 100,000 & 100,000 \\
Optimizer & Adam & Adam & Adam \\
Initial learning rate & $2\times10^{-4}$ & $2\times10^{-4}$ & $2\times10^{-4}$ \\
Learning-rate decay & cosine & cosine & cosine \\
Linear warmup updates & 1,000 & 100 & 0 \\
Cosine decay updates & 99,000 & 99,900 & 100,000 \\
EMA coefficient & 0.999 & 0.999 & 0.999 \\
Linear diffusion schedule $(\beta_0,\beta_1)$ & $(0.001,5)$ & $(0.001,5)$ & $(0.01,1)$ \\
Minimum training time & $10^{-3}$ & $2\times10^{-4}$ & $10^{-3}$ \\
Forward GRW steps & 100 & 100 & 16 \\
Malliavin covariance regularization & $10^{-6}$ & $10^{-6}$ & $10^{-8}$ (relative) \\
Malliavin Hutchinson probes & Rademacher, $R=1$ & Rademacher, $R=1$ & Rademacher, $R=1$ \\
Time weight $\lambda_{\mathrm{time}}$ & $0,5$ & $0,5$ & $0$ \\
Likelihood weighting & ISM only & ISM only & all methods \\
Training seeds & $0,1,2$ & $0,1,2$ & $0,1,2$ \\
\bottomrule
\end{tabular}
\caption{Main training settings for the 100,000-update comparisons.}\label{tab:audited-settings}
\end{table*}

Table~\ref{tab:audited-settings} reports the settings used for the main comparisons;
Section~\ref{app:supp:so3-probe-ablation} separately varies the number of
Hutchinson probes on $SO(3)$.

Table~\ref{tab:audited-settings} specifies the numerical settings for the Malliavin covariance regularization and Hutchinson estimator discussed in Section~\ref{app:supp:numerical-options}. The diagonal regularization is $10^{-6}$ on Earth and $SO(3)$. For NYC Taxi, relative regularization uses the matrix
\[
 [\gamma_t^\Delta]
 +10^{-8}\frac{\operatorname{tr}([\gamma_t^\Delta])}{55}I_{55},
\]
where $55=\dim\mathrm{SPD}(10)$ is the tangent-space dimension.

Likelihood weighting is enabled for ISM only on Earth and $SO(3)$, and for all three methods on Taxi. ISM evaluates its divergence exactly on Earth and $SO(3)$ and uses Rademacher Hutchinson estimation on Taxi.

\paragraph{Training-time sampling and loss weighting.}
Table~\ref{tab:training-time-weights} gives the training-time distributions and base loss coefficients used in our implementation, with the losses expressed in score space. Training times are drawn independently for each minibatch element. The coefficients multiply the squared target error for Malliavin, Varadhan, and Spectrum, and the ISM objective, respectively. We use $\beta(t)=\beta_0+(\beta_1-\beta_0)t$ and $B(t)=\int_0^t\beta(u)\,du$.

\begin{table}[htbp]
\centering\small
\begin{tabular}{llll}
\toprule
Setting & Training-time distribution & \multicolumn{2}{c}{Base loss coefficient} \\
\cmidrule(lr){3-4}
 & & Malliavin / Varadhan / Spectrum & ISM \\
\midrule
Earth & $t\sim\mathcal U[10^{-3},1]$ & $1-e^{-B(t)}$ & $\beta(t)$ \\
$SO(3)$ & $t\sim\mathcal U[2\times10^{-4},1]$ & $1-e^{-B(t)}$ & $\beta(t)$ \\
NYC Taxi & $t\sim\mathcal U[10^{-3},1]$ & $\beta(t)$ & $\beta(t)$ \\
\bottomrule
\end{tabular}
\caption{Training-time sampling and base coefficients of the score-space losses in our implementation. Spectrum is used only for Earth.}\label{tab:training-time-weights}
\end{table}

The network's tangent-vector output is scaled by $(1-e^{-B(t)})^{-1/2}$ on Earth and $SO(3)$, and by $B(t)^{-1/2}$ on Taxi, to obtain the score used in these losses. The exponential factor $\exp(-\lambda_{\mathrm{time}}t)$ multiplies the base coefficients in Table~\ref{tab:training-time-weights}, and the loss is averaged over the minibatch. For $\lambda_{\mathrm{time}}=0$, the exponential factor is one; the remaining time dependence is determined by the base loss coefficient.

\paragraph{Diffusion schedule in the GRW implementation.}
Write $\sigma(t)=\sqrt{\beta(t)}$ and $B(t)=\int_0^t\beta(s)\,ds$. At each sampled training time $t$, the Malliavin implementation uses a fixed number $m_t$ of Gaussian increments. For Earth and $SO(3)$, $m_t=100$ and the increment variances are
\[
 a_k=\varepsilon+\frac{k(t-\varepsilon)}{m_t-1},\qquad
 b_k=\beta(a_k)\frac{t-\varepsilon}{m_t},
 \quad k=0,\ldots,m_t-1.
\]
Here $\varepsilon=10^{-3}$ for Earth and $\varepsilon=2\times10^{-4}$ for $SO(3)$. The coefficient evaluation points include both $\varepsilon$ and $t$. Step $k+1$ adds the tangent increment $\sqrt{b_k}\,u(x)Z_{k+1}$ through $\Exp_x$, with $u(x)z=P(x)z$ on $S^2$ and $u(R)z=\sum_{\ell=1}^3z_\ell RE_\ell$ on $SO(3)$.
For Taxi, $m_t=16$, $r_k=kt/m_t$, and $b_k=B(r_{k+1})-B(r_k)$; $u(X)$ is given by the Cholesky frame in Section~\ref{app:supp:spd-frame}. Thus $q=300$ on Earth and $SO(3)$, and $q=880$ on $\mathrm{SPD}(10)$.
For fixed $t>\varepsilon$ (or $t>0$ for Taxi), these deterministic positive scales define a finite Gaussian map. Sections~\ref{app:supp:grw-derivatives}--\ref{app:supp:finite} identify its derivatives and covering weights under the stated regularity, nondegeneracy, and integrability assumptions. Applying the general score formula to this map gives the fixed-distribution identity of Theorem~\ref{app:thm:finite}, with the density assumption imposed on this discrete law. It does not require that different training times use a common partition. Approximation of the continuous-time score remains a separate question.

\paragraph{Computing environments.}
Earth and $SO(3)$ training used an NVIDIA V100 (32 GB), and Taxi training used an NVIDIA RTX A4000 (16 GB). CPU execution was used for the Earth and $SO(3)$ generation-distribution evaluations in Sections~\ref{app:supp:earth}--\ref{app:supp:so3}. Geometric operations use Geomstats with its JAX backend~\citep{miolane2020geomstats}. The main software versions documented in the available environment records are listed below.
\begin{center}
\small
\begin{tabular}{lll}
\toprule
Software & Earth / $SO(3)$ & NYC Taxi \\
\midrule
Python & 3.9.19 & 3.12.3 \\
JAX & 0.3.15 & 0.7.2 \\
jaxlib & 0.3.15+cuda11.cudnn805 & 0.7.2 (CUDA13 plugin 0.7.2) \\
\bottomrule
\end{tabular}
\end{center}

\section{Additional numerical evaluations}
\label{app:supp:additional-evaluations}

\subsection{Covariance diagnostics and regularization}
\label{app:supp:covariance-diagnostics}
We evaluated the unregularized Malliavin covariance in orthonormal tangent coordinates. On $S^2$, we selected 64 Earthquake observations without replacement and evaluated each time in Table~\ref{app:tab:covariance-diagnostics}; on $\mathrm{SPD}(10)$, we used a batch of 32 training examples at each of the six positive-duration evaluation times. The diagnostic seed was 20261119. We classify a covariance as near-singular when its smallest eigenvalue is below $10^{-8}$.

At $t=0.001$ on $S^2$, all 64 minimum eigenvalues were zero, and none of the unregularized targets was finite. The sampler starts at $\varepsilon=0.001$ and uses $\Delta_t=(t-\varepsilon)/m_t$ in each of its $m_t=100$ updates. Thus every tangent increment has zero variance at this time, $F_t^\Delta(x_0,z)=x_0$ is independent of $z$, and $D_zF_t^\Delta=0$. The updates are executed, but the diffusion duration is zero. The positive last-step scale required in Section~\ref{app:supp:grw-assumptions} is absent at this boundary value.

At each of $t=0.003,0.01,0.03,0.1,0.3,0.7$, the $S^2$ and $\mathrm{SPD}(10)$ diagnostics found no near-singular or non-finite samples. On $\mathrm{SPD}(10)$ at $t=0.7$, the observed minimum eigenvalue was $0.0742501$, and the median and maximum condition numbers were $27.14$ and $72.69$. These are finite-sample diagnostics at the specified times. The moment conditions for inverse covariances and weights remain assumptions as stated in Section~\ref{app:supp:grw-assumptions}.

\begin{table}[htbp]
\centering\small
\setlength{\tabcolsep}{4pt}
\caption{Covariance diagnostics. The minimum eigenvalue is the minimum over the indicated sample at each time; the condition-number columns give the median and maximum over samples. The last two columns are counts divided by sample size. The condition number of the zero matrix at $t=0.001$ is undefined and is denoted by a dash.}
\label{app:tab:covariance-diagnostics}
\begin{tabular}{@{}llrrrrr@{}}
\toprule
Manifold & $t$ & Minimum eigenvalue & $\kappa$ median & $\kappa$ max & Near-singular & Non-finite \\
\midrule
$S^2$ & 0.001 & $0$ & --- & --- & $64/64$ & $0/64$ \\
$S^2$ & 0.003 & $2.17184\times10^{-5}$ & 1 & 1.00001 & $0/64$ & $0/64$ \\
$S^2$ & 0.01 & $2.48908\times10^{-4}$ & 1.00004 & 1.00017 & $0/64$ & $0/64$ \\
$S^2$ & 0.03 & $0.002022111$ & 1.00043 & 1.00102 & $0/64$ & $0/64$ \\
$S^2$ & 0.1 & $0.01415846$ & 1.00527 & 1.01217 & $0/64$ & $0/64$ \\
$S^2$ & 0.3 & $0.0629886$ & 1.02888 & 1.12426 & $0/64$ & $0/64$ \\
$S^2$ & 0.7 & $0.08457294$ & 1.20742 & 1.72267 & $0/64$ & $0/64$ \\
$\mathrm{SPD}(10)$ & 0.003 & $3.36223\times10^{-5}$ & 1.03566 & 1.04656 & $0/32$ & $0/32$ \\
$\mathrm{SPD}(10)$ & 0.01 & $1.42004\times10^{-4}$ & 1.07926 & 1.10026 & $0/32$ & $0/32$ \\
$\mathrm{SPD}(10)$ & 0.03 & $6.67151\times10^{-4}$ & 1.18142 & 1.23053 & $0/32$ & $0/32$ \\
$\mathrm{SPD}(10)$ & 0.1 & $0.004605315$ & 1.62471 & 1.78617 & $0/32$ & $0/32$ \\
$\mathrm{SPD}(10)$ & 0.3 & $0.0228029$ & 3.64791 & 4.83751 & $0/32$ & $0/32$ \\
$\mathrm{SPD}(10)$ & 0.7 & $0.07425007$ & 27.1444 & 72.6865 & $0/32$ & $0/32$ \\
\bottomrule
\end{tabular}
\end{table}

\paragraph{Paired change after removing regularization.}
We compare numerical targets on the same initial observations and Gaussian paths, with identical Hutchinson probes. Let $\widehat S_i^{\mathrm{reg}}$ be the target with the default regularization and $\widehat S_i^{(0)}$ the target with regularization removed, both at $x_i$. On $S^2$ the default matrix is $[\gamma_t^\Delta]+10^{-6}I_2$; on $\mathrm{SPD}(10)$ it is $[\gamma_t^\Delta]+10^{-8}\tr([\gamma_t^\Delta])I_{55}/55$.

\begin{samepage}
For the index set $I$ of pairs with finite targets, the reported relative RMSE is
\begin{equation}
 r_{\mathrm{reg}}=
 \left(\frac{\sum_{i\in I}|\widehat S_i^{(0)}-\widehat S_i^{\mathrm{reg}}|_g^2}
 {\max\{\sum_{i\in I}|\widehat S_i^{\mathrm{reg}}|_g^2,10^{-30}\}}\right)^{1/2}.
 \label{app:eq:paired-target-relative-rmse}
\end{equation}
\end{samepage}
The numerator and denominator are summed over samples before division. On $S^2$, the ambient Euclidean norm equals the tangent norm; on SPD, the code uses orthonormal Cholesky-frame coordinates, whose Euclidean norm equals the AIRM tangent norm. All 64 pairs on $S^2$ and all 32 pairs on SPD are finite at each time in Table~\ref{app:tab:regularization-diagnostics}, and paired endpoints agree exactly in the recorded comparison. The values measure changes in numerical targets, rather than conditional-mean bias or changes in generation quality.

\begin{table}[htbp]
\centering\small
\caption{Relative RMSE after removing regularization, with the default regularized target in the denominator. The columns use different units as indicated.}
\label{app:tab:regularization-diagnostics}
\begin{tabular}{@{}lrr@{}}
\toprule
$t$ & $S^2$ (\%) & $\mathrm{SPD}(10)$ ($10^{-8}$) \\
\midrule
0.003 & 4.55234 & 1.00063 \\
0.01 & 0.390443 & 1.00111 \\
0.03 & 0.0441035 & 1.00414 \\
0.1 & 0.00431078 & 1.02685 \\
0.3 & 0.000791806 & 1.21388 \\
0.7 & 0.000508369 & 2.7729 \\
\bottomrule
\end{tabular}
\end{table}

\subsection{Direct score accuracy on Earthquake}
\label{app:supp:additional-accuracy}
We evaluate the final 100,000-update EMA score networks from the Earthquake comparison on $S^2$, for training seeds $0,1,2$ and both fixed values of $\lambda_{\mathrm{time}}$.
For each seed, the reference is the marginal score obtained by applying the heat kernel to its empirical training distribution of 4,896 observations. We choose 32 initial training observations without replacement and generate evaluation points with the 100-step forward GRW. At each seed and time, all methods and both time weights use the same evaluation points and reference.

The reference is computed in float64 by a heat-kernel-weighted average of conditional scores, using the spectral expansion with truncation $n_{\max}=200$ at $t=0.1,0.3,0.7$ and diffusion time $B(t)=\int_0^t\beta(s)\,ds$. Mixture sums use log-sum-exp accumulation. Components with non-finite log-kernel or conditional score are assigned zero weight. At $t=0.1$, between 2,060 and 4,341 of the 4,896 components remain finite per evaluation point; at $t=0.3,0.7$, all components are finite. All reference vectors and network scores at the reported times are finite.

For a fixed run and time, let $x_i$ be the 32 evaluation points and $s_{\mathrm{ref},t}(x_i)$ the computed reference. We use
\begin{equation}
 \mathrm{relative\ RMSE}
 =\left(
 \frac{\sum_{i=1}^{32}|s_\theta(t,x_i)-s_{\mathrm{ref},t}(x_i)|_g^2}
 {\sum_{i=1}^{32}|s_{\mathrm{ref},t}(x_i)|_g^2}
 \right)^{1/2}.
 \label{app:eq:learned-score-relative-rmse}
\end{equation}
Tables~\ref{app:tab:direct-score} and~\ref{app:tab:direct-score-baselines} report the arithmetic mean of the run-level relative RMSE across the three training seeds, rather than an error computed after pooling seeds. These are learned-score errors against a truncated spectral reference, distinct from pathwise target differences.

\begin{table}[htbp]
\centering
\caption{Relative RMSE of the learned Malliavin score on Earthquake. Each row fixes the training-time weight; entries are means across three training seeds.}
\label{app:tab:direct-score}
\begin{tabular}{@{}lrrr@{}}
\toprule
$\lambda_{\mathrm{time}}$ & $t=0.1$ & $t=0.3$ & $t=0.7$\\
\midrule
0 & 0.1372 & 0.0534 & 0.0760\\
5 & 0.0441 & 0.0328 & 0.1030\\
\bottomrule
\end{tabular}
\end{table}

\begin{table}[htbp]
\centering
\caption{Corresponding learned-score relative RMSEs for the comparison methods, using the same evaluation points and reference as Table~\ref{app:tab:direct-score}. Entries are means across three training seeds.}
\label{app:tab:direct-score-baselines}
\begin{tabular}{@{}lcrrr@{}}
\toprule
Method & $\lambda_{\mathrm{time}}$ & $t=0.1$ & $t=0.3$ & $t=0.7$\\
\midrule
Varadhan & 0 & 0.0407 & 0.0465 & 0.4417\\
Varadhan & 5 & 0.0458 & 0.0506 & 0.4482\\
Spectrum & 0 & 0.3533 & 0.0656 & 0.0925\\
Spectrum & 5 & 0.3611 & 0.1076 & 0.3428\\
ISM & 0 & 0.0852 & 0.0455 & 0.0638\\
ISM & 5 & 0.1203 & 0.0802 & 0.2030\\
\bottomrule
\end{tabular}
\end{table}

\subsection{GRW step refinement on $S^2$}
\label{app:supp:step-refinement}
We compare 800 and 1,600 GRW steps at $t=0.7$, using the same four initial Earthquake observations, selected with seed 20261119. Both computations use sampler start time $\varepsilon=0.001$, covariance regularization $\lambda=10^{-6}$, and the exact weight divergence. Thus this diagnostic compares regularized pathwise targets without Hutchinson sampling noise.

We draw the finest standard Gaussian sequence and set $Z^{(800)}_k=(Z^{(1600)}_{2k-1}+Z^{(1600)}_{2k})/\sqrt2$, for $k=1,\ldots,800$. Each resolution applies its own deterministic GRW coefficients to this coupled sequence.
Since the targets lie in different tangent spaces, we parallel transport the coarse target from its point $x$ to the fine point $y$ along the shortest spherical geodesic, using $\mathcal P_{x\to y}(v)=v-\langle v,y\rangle(x+y)/(1+\langle x,y\rangle)$.
Writing $\widetilde S_i=\mathcal P_{X_i^{(800)}\to X_i^{(1600)}}(S_i^{(800)})$, the reported relative RMSE is
\begin{equation}
 \left(\frac{\sum_{i=1}^4\|\widetilde S_i-S_i^{(1600)}\|_2^2}
 {\sum_{i=1}^4\|S_i^{(1600)}\|_2^2}\right)^{1/2},
 \label{app:eq:step-refinement-relative-rmse}
\end{equation}
and the mean cosine is $\frac14\sum_{i=1}^4\langle\widetilde S_i,S_i^{(1600)}\rangle/(\|\widetilde S_i\|_2\|S_i^{(1600)}\|_2)$.
All four pairs are finite. The relative RMSE is $3.6311\%$ and the mean cosine is $0.999851$. These values measure the observed difference between the two partitions at this time, rather than an error against the continuous-time score or a convergence rate.

\subsection{Log-likelihood evaluation}
\label{app:supp:test-likelihood}
We evaluate the final 100,000-update EMA checkpoints with $\lambda_{\mathrm{time}}=5$.
For Earthquake, each training seed defines an $80/10/10$ split, shared across methods, with 612 held-out test observations.
For $SO(3)$, the evaluator uses 19,968 samples (39 batches of 512) from the synthetic target distribution in Section~\ref{app:supp:so3}. It restarts the sample generator at dataset seed 0 and consumes one batch for model initialization before evaluation. We therefore report target-sample likelihood for this protocol; it does not define an independent held-out test split.
We compute log-likelihood by integrating the probability-flow ODE and its divergence, using exact divergence and absolute and relative tolerances $10^{-5}$ on $[10^{-3},1]$.
For each training seed, we average the log-likelihood over the evaluation samples. Table~\ref{app:tab:test-likelihood} reports the arithmetic mean and sample standard deviation of these three seed-level averages, computed from the full-precision metric records.
ISM has the highest mean on Earthquake; on $SO(3)$, Malliavin and Varadhan have close values and both exceed ISM.

\begin{table}[htbp]
\centering
\caption{Log-likelihood evaluation at $\lambda_{\mathrm{time}}=5$: mean $\pm$ sample standard deviation across three training seeds. Earthquake uses held-out test observations; $SO(3)$ uses samples from the synthetic target. Higher is better.}
\label{app:tab:test-likelihood}
\begin{tabular}{@{}lrr@{}}
\toprule
Method & Earthquake ($S^2$) & $SO(3)$\\
\midrule
Malliavin & $-0.0464\pm0.0455$ & $0.1790\pm0.0006$\\
Varadhan & $-0.0488\pm0.0386$ & $0.1831\pm0.0021$\\
ISM & $0.0302\pm0.0549$ & $0.0175\pm0.0617$\\
\bottomrule
\end{tabular}
\end{table}

\subsection{Training time and GPU memory}
\label{app:supp:runtime}
We compare the first 200 training updates on Earthquake ($S^2$), with batch size 512, training seed 0, and $\lambda_{\mathrm{time}}=0$, on an NVIDIA Tesla V100 PCIe GPU with 32 GB memory.
The three methods run sequentially in one job with validation and plotting disabled.
Table~\ref{app:tab:matched-cost} gives seconds per update from the recorded training time divided by 200 (\texttt{train/mean\_time\_per\_it}). The interval includes the initial JIT compilation and all 200 updates; no updates are discarded for timing warmup. Model and dataset initialization occur before this interval, and the final checkpoint is saved after it.
The training loop checks the loss on the host after each update, which synchronizes that loss computation.

\begin{table}[htbp]
\centering
\caption{Earthquake training cost for the first 200 updates, including initial compilation, with batch size 512. GPU memory is the maximum observed process memory.}
\label{app:tab:matched-cost}
\begin{tabular}{@{}lrr@{}}
\toprule
Method & Seconds per update & Observed peak GPU memory (MiB)\\
\midrule
Malliavin & 0.105 & 617\\
Varadhan & 0.0189 & 607\\
ISM & 0.0262 & 607\\
\bottomrule
\end{tabular}
\end{table}

We monitor the Python process by querying its PID with \texttt{nvidia-smi}, with a 0.1-second sleep between queries, and take the maximum recorded memory usage over the process lifetime.
In this comparison, Malliavin takes about 5.6 times the update time of Varadhan and 4.0 times that of ISM, with 10 MiB more observed peak memory.
Its computation differentiates through all forward GRW steps up to each sampled terminal time. Computing the covering-weight divergence then differentiates the weight, including the covariance solve.

\end{document}